\PassOptionsToPackage{table}{xcolor}
\documentclass[11pt,a4paper]{article}

\usepackage[numbers,sort&compress]{natbib}
\usepackage{amsmath}
\usepackage{polyu-vclab}

\usepackage{booktabs}
\usepackage{multirow}
\usepackage{array}
\usepackage{tabularx}
\usepackage{makecell}
\usepackage{wrapfig}
\usepackage{soul}
\usepackage{xspace}
\usepackage{algorithm}
\usepackage{algpseudocode}

\usepackage[capitalize]{cleveref}
\crefname{section}{Sec.}{Secs.}
\Crefname{section}{Section}{Sections}
\Crefname{table}{Table}{Tables}
\crefname{table}{Tab.}{Tabs.}

\providecommand{\sopdbest}[1]{{\color[HTML]{FF0000}\textbf{#1}}}
\providecommand{\sopdsecond}[1]{{\color[HTML]{6434FC}\textbf{#1}}}
\definecolor{lightpink}{rgb}{0.980, 0.941, 0.941}
\definecolor{avgblue}{RGB}{255,247,220}

\definecolor{firstcolor}{RGB}{170,45,45}
\definecolor{secondcolor}{RGB}{40,90,160}
\definecolor{thirdcolor}{RGB}{35,120,80}

\makeatletter
\DeclareRobustCommand\onedot{\futurelet\@let@token\@onedot}
\def\@onedot{\ifx\@let@token.\else.\null\fi\xspace}
\providecommand{\eg}{e.g\onedot}
\providecommand{\ie}{i.e\onedot}

\makeatother

\setPolyULogo{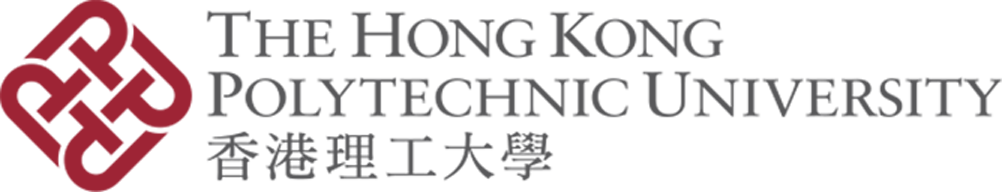}
\setVCLabLogo{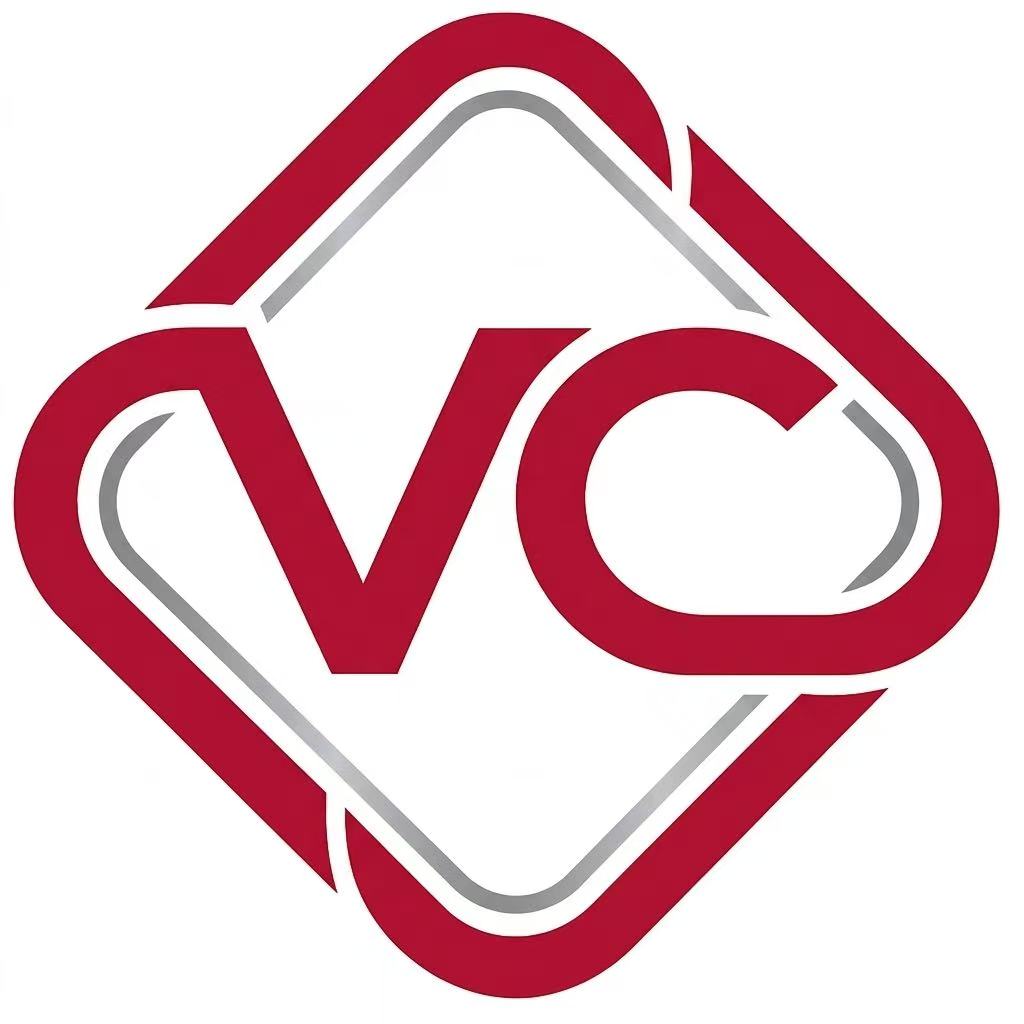}
\setEyebrow{PolyU VCLab\,\textbullet\,Preprint 2026}
\setReportTag{Visual Computing Lab\,\textperiodcentered\,The Hong Kong Polytechnic University}

\papertitle{SOPD-UIR: Generative Unified Image Restoration via Sub-trajectory On-Policy Distillation}

\paperauthors{%
  Qiaosi Yi\affilmark{1,2}\quad
  Zhengqiang Zhang\affilmark{1,2}\quad
  Shuaizheng Liu\affilmark{1,2}\quad
  Chenxi Xie\affilmark{1,2}\\[2pt]
  Lingchen Sun\affilmark{1,2}\quad
  Yuhui Wu\affilmark{1,2}\quad
  Jixin Zhao\affilmark{1,2}\quad
  Lei Zhang\affilmark{1,2}\correspondmark
}

\paperaffil{%
  \affilmark{1}\,The Hong Kong Polytechnic University\quad
  \affilmark{2}\,OPPO Research Institute
}

\papernotes{%
  \correspondmark\,Corresponding author.%
}

\renewenvironment{abstract}{\begin{vclabAbstract}\noindent\textbf{Abstract.}\enspace}{\end{vclabAbstract}}

\makeatletter

\renewenvironment{figure*}[1][tbp]{\begin{vclaborigfigure}[#1]}{\end{vclaborigfigure}}

\renewenvironment{table*}[1][tbp]{\begin{table}[#1]}{\end{table}}
\makeatother

\begin{document}
\maketitleVCLab

\begin{abstract}
Generative unified image restoration (UIR) methods usually employ pre-trained text-to-image priors to address different restoration tasks, which, however, often introduce additional architectural overhead. In this paper, we propose a novel on-policy distillation (OPD) post-training framework that employs task-specific teachers to guide a unified model along its own generation trajectories, improving restoration performance without modifying the model architecture. We argue that effective OPD in UIR depends not only on how to supervise the student's generation trajectory but also on the teachers' supervision objectives. To this end, we train independent teacher models for individual restoration tasks and adopt velocity-space alignment for effective trajectory supervision. Furthermore, to alleviate the computational overhead of full-trajectory OPD, we introduce \textbf{S}ub-trajectory \textbf{OPD} (\textbf{SOPD}), which randomly selects a local trajectory window for gradient propagation at each iteration, enabling efficient optimization across different trajectory segments while preserving complete on-policy rollouts. We further distill our proposed method, namely \textbf{SOPD-UIR}, into a single-step model, extending its performance gains to single-step restoration. Extensive experiments demonstrate that SOPD-UIR consistently improves restoration performance over previous state-of-the-arts across diverse tasks. The code can be found
at https://github.com/PolyU-VCLab/SOPD-UIR.
\end{abstract}
\section{Introduction}
\label{sec:intro}

Image restoration (IR)~\cite{dong2015image,zhang2017beyond,edsr,yi2021structure,zamir2022restormer,peng2025directing,liang2021swinir,chen2024faithdiff,wu2023learning,sun2026one,codsr} aims to recover high-quality (HQ) images from low-quality (LQ) observations degraded by various factors~(\eg noise, blur, and rain). Traditional IR methods typically require separate models for different degradation types, leading to increased deployment costs. To address this limitation, unified image restoration (UIR)~\cite{AirNet,PromptIR,unirestore,UIRsurvey,diffuir,foundirv2,mperceiver,fluxir,fapeir} has emerged to handle multiple restoration tasks within a single model. Early UIR methods (\eg, AirNet~\cite{AirNet} and PromptIR~\cite{PromptIR}) primarily adopt a regression-based learning paradigm to improve restoration performance through architectural innovations, including CNN- and Transformer-based networks \cite{valanarasu2021transweather,gridformer,chen2023comparative,MoCE-IR,tian2025degradation}. Nevertheless, these methods typically rely on pixel-wise reconstruction losses, often limiting their ability to recover realistic details.

Recently, diffusion models~\cite{ho2020denoising,rombach2022high,sdxl} have demonstrated remarkable capabilities in generating realistic image details, promoting the development of generative UIR. Early generative UIR methods~\cite{DA-CLIP,diffuir,li2025foundir} primarily focus on training diffusion-based restoration models from scratch to handle diverse degradations. To provide task-aware guidance and alleviate interference among restoration tasks, DA-CLIP~\cite{DA-CLIP} introduces an image controller to extract degradation-aware prompts as conditions for diffusion-based restoration. With the emergence of pre-trained text-to-image (T2I) models~\cite{sd2.1,sdxl,flux,Qwen-Image-Edit}, recent UIR methods~\cite{jiang2024autodir,kong2026mimditmoemoediffusion,foundirv2,fluxir,fapeir} have adapted T2I models to enhance restoration performance across diverse degradations. Built upon SDXL~\cite{sdxl}, FoundIR-v2~\cite{foundirv2} introduces data equilibrium scheduling and a mixture-of-experts (MoE)-driven scheduler to balance multi-task training and adaptively allocate generative priors across different tasks. 

Although T2I-based UIR approaches have achieved promising performance, effectively integrating heterogeneous restoration capabilities into a unified model remains challenging. The optimization objectives of different restoration tasks may not be aligned, and task interference can be introduced. 
Existing approaches \cite{conde2024instructir,jiang2024autodir,DA-CLIP,foundirv2,fapeir} attempt to improve task adaptability through degradation-aware prompts and MoE, but often require additional architectural modifications. This motivates us to explore an alternative post-training strategy to enhance UIR's performance without modifying the model architecture.

\begin{figure}
    \centering
    \includegraphics[width=0.6\linewidth]{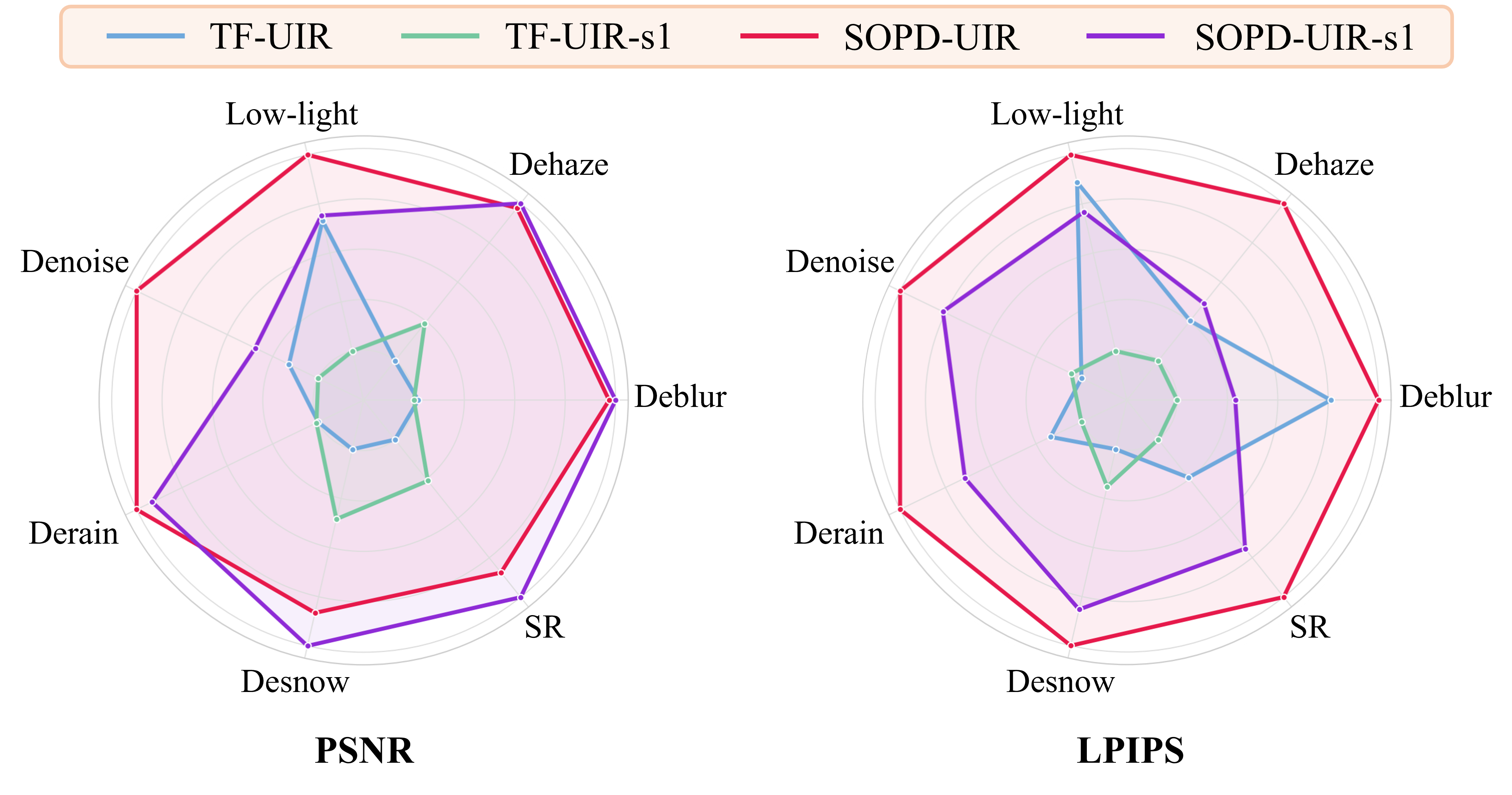}
    \vspace{-2mm}
    \caption{Performance comparison between SOPD-UIR and its task-prompt-free baseline TF-UIR (the starting point for SOPD post-training) in terms of PSNR and LPIPS across seven image restoration tasks. SOPD-UIR-s1 and TF-UIR-s1 denote the single-step variants of SOPD-UIR and TF-UIR, respectively. Obviously, SOPD-UIR consistently outperforms the baseline TF-UIR, with this advantage also retained in the single-step setting.}
    \label{fig:intro}
    \vspace{-2mm}
\end{figure}

Recently, post-training techniques, including reinforcement learning (RL)~\cite{wallace2024diffusion,liu2025flow} and on-policy distillation (OPD)~\cite{OPDLLM,li2026diffusionopd}, have demonstrated remarkable success in enhancing the capabilities of large language models (LLMs) and image generation models. To alleviate reward conflicts in multi-reward RL, DiffusionOPD~\cite{li2026diffusionopd} assigns different reward objectives to separate teachers and aligns the student's predictions with the corresponding teachers at intermediate states along the student's generation trajectories. Inspired by this paradigm, we raise a natural question: \textit{Can OPD alleviate the task conflicts and enhance the performance of generative UIR?}
However, extending OPD from T2I generation to UIR faces two challenges. First, DiffusionOPD constructs reward-specific teachers by fine-tuning pre-trained models with task-specific RL rewards. Applying this strategy to UIR requires carefully designed reward functions. Second, DiffusionOPD computes distillation losses across the entire denoising trajectory, incurring substantial computational overhead.

To address these challenges, we propose a novel OPD-based post-training framework to improve UIR's performance by providing task-specific supervision along selected segments of the model's own trajectories. 
We argue that effective OPD for UIR depends not only on supervising the model's self-generated trajectories, but also on the teacher's capabilities and supervision objectives. Specifically, instead of relying on fine-tuned teachers through RL, we  train independent restoration teacher models for individual degradation tasks to provide specialized restoration guidance. By investigating different distillation objectives, including denoising transition, clean-image prediction, and velocity alignment, we find that velocity-space supervision achieves more effective distillation for UIR. To reduce the computational overhead of full-trajectory OPD, which requires gradient computation across all denoising steps, we introduce \textbf{S}ub-trajectory \textbf{OPD} (\textbf{SOPD}), which randomly selects a local trajectory window from the student's complete trajectory and performs gradient updates within the selected sub-trajectory. By optimizing different trajectory segments across iterations, SOPD substantially reduces training overhead while maintaining effective trajectory supervision.

To further improve the inference efficiency of our proposed method, namely \textbf{SOPD-UIR}, we distill it into a single-step model, denoted by SOPD-UIR-s1, using Shortcut Models~\cite{frans2025one}. 
As shown in \cref{fig:intro}, SOPD-UIR significantly outperforms its task-prompt-free baseline, denoted by TF-UIR, which is the starting point for SOPD post-training (see Sec. \ref{sec:method} for details), across the seven restoration tasks. Similar observations go to their single-step variants. Extensive experiments in Sec. \ref{sec:Experiment} demonstrate that SOPD-UIR consistently improves restoration quality, outperforming existing state-of-the-art UIR approaches without introducing additional inference-time parameters.
Our main contributions are summarized as follows:
\begin{itemize}[leftmargin=1.5em]
\item  We propose SOPD-UIR, a novel OPD-based post-training framework that improves generative UIR performance without modifying the model architecture.

\item  To provide effective supervision tailored to UIR, we independently train task-specific restoration teachers and identify velocity-space alignment as an effective strategy for on-policy supervision.

\item  To improve training efficiency, we introduce sub-trajectory on-policy distillation (SOPD), which restricts gradient computation to randomly selected trajectory windows, substantially reducing training overhead.

\item  {We further distill multi-step SOPD-UIR into a single-step SOPD-UIR, demonstrating that the performance gains from OPD are preserved after single-step distillation.}
\end{itemize}

\section{Related Work}
\label{sec:RelatedWork}

\noindent\textbf{Regression-based UIR.} Conventional UIR methods primarily adopt regression-based learning frameworks to perform multiple restoration tasks within a single model. To handle diverse degradations, existing methods have explored degradation-aware representation learning~\cite{AirNet,guo2024onerestore}, prompt-based guidance~\cite{PromptIR,tian2025degradation,conde2024instructir}, frequency-aware modeling~\cite{cui2025adair}, and mixture-of-experts architectures~\cite{MoCE-IR}. Specifically, AirNet~\cite{AirNet} learns degradation representations through contrastive learning, while PromptIR~\cite{PromptIR} employs learnable prompts for adaptive restoration. InstructIR~\cite{conde2024instructir} uses human-written instructions to guide restoration across diverse degradations. AdaIR~\cite{cui2025adair} adaptively mines low- and high-frequency features and facilitates their interactions through bidirectional modulation. MoCE-IR~\cite{MoCE-IR} further introduces expert-based modeling to accommodate heterogeneous restoration tasks. Despite their effectiveness, these methods primarily optimize pixel-wise reconstruction fidelity, which can limit the synthesis of realistic textures and fine details.

\vspace{+1mm}
\noindent\textbf{Generative UIR.} Diffusion models have been widely used in UIR to synthesize realistic details. Early methods~\cite{DA-CLIP,diffuir,li2025foundir} typically train diffusion-based restoration models from scratch to handle diverse degradations. DA-CLIP~\cite{DA-CLIP} introduces an image controller to extract degradation-aware representations for conditional restoration, while FoundIR~\cite{li2025foundir} employs a generalist model for degradation removal and task-specific experts for quality refinement. Recently, generative UIR approaches~\cite{foundirv2,fluxir,fapeir} have increasingly leveraged the powerful generative priors of pre-trained T2I models. AutoDIR~\cite{jiang2024autodir} uses automatically inferred degradation prompts to guide a latent diffusion and incorporates a structural correction module to improve fidelity. MPerceiver~\cite{mperceiver} learns degradation-adaptive textual and visual prompts to guide SD~\cite{sd2.1}. More recently, Flux-IR~\cite{fluxir} adapts FLUX~\cite{flux} for UIR through task-specific prompts and a lightweight adapter for LQ image conditioning, while FAPE-IR~\cite{fapeir} combines VLM-generated category-aware prompts with frequency-aware MoE for adaptive restoration. While these methods have achieved promising performance, they often rely on task-specific prompts or additional architectural components. This motivates us to explore post-training to improve UIR without modifying the model architecture.

\vspace{+1mm}
\noindent\textbf{Post-training for Generative Models.}
Recent studies have adapted post-training techniques from large language models~(LLMs), including reinforcement learning (RL) and on-policy distillation (OPD), to image generation models. RL-based post-training aims to improve generation quality and alignment with task-specific objectives through reward feedback. Representative methods include Diffusion-DPO~\cite{wallace2024diffusion}, which optimizes diffusion models using pairwise preferences, and Flow-GRPO~\cite{liu2025flow}, which applies online RL to flow matching models. However, when jointly optimizing multiple rewards, RL-based methods can suffer from conflicting updates and imbalanced optimization. Unlike RL, OPD~\cite{li2026diffusionopd,fang2026flow} trains the student model on its own generated states with guidance from teacher models. Specifically, DiffusionOPD~\cite{li2026diffusionopd} applies OPD to T2I generation to alleviate conflicts in multi-reward RL. It first optimizes reward-specific teachers independently through RL and then integrates their capabilities into a unified student via OPD. However, how to apply the OPD techniques to generative UIR remains an unsolved problem, which is the goal of this work.

\section{Preliminaries of OPD}
\label{sec:Preliminaries}

OPD \cite{OPDLLM} aligns a student model's generative behavior with that of teacher models through dense supervision along its own generation trajectories. DiffusionOPD~\cite{li2026diffusionopd} extends this paradigm to diffusion models to alleviate reward conflicts in multi-reward RL. Specifically, it independently optimizes reward-specific teachers through RL and integrates their specialized capabilities into a unified model by minimizing the reverse Kullback--Leibler (KL) divergence between their denoising transition distributions:
\begin{equation}
\mathcal{L}_{\mathrm{OPD}}
=
\mathbb{E}_{\tau\sim p_S}
\left[
\sum_{t=1}^{T}
D_{\mathrm{KL}}
\left(
p_S(\cdot\mid x_t)
\Vert
p_T(\cdot\mid x_t)
\right)
\right],
\label{eq:opd_kl}
\end{equation}
where $\tau=\{x_T,\ldots,x_0\}$ denotes the student-generated denoising trajectory, and $p_S(\cdot\mid x_t)$ and $p_T(\cdot\mid x_t)$ represent the one-step denoising transition distributions of the student and the corresponding teacher, respectively. 
Accordingly, DiffusionOPD directly minimizes the discrepancy between the predicted next states using a transition-matching objective, formulated up to a constant factor as:
\begin{equation}
\mathcal{L}_{\mathrm{OPD}}
=
\mathbb{E}_{\tau\sim p_S}
\left[
\sum_{t=1}^{T}
\left\|
\hat{x}_{t-1}^{stu}
-
\hat{x}_{t-1}^{tea}
\right\|_2^2
\right],
\label{eq:opd_x}
\end{equation}
where $\hat{x}_{t-1}^{stu}$ and $\hat{x}_{t-1}^{tea}$ denote the next-state predictions of the student and teacher, respectively. Both predictions are computed from the same student-generated state $x_t$.
\section{Method}
\label{sec:method}

\begin{figure*}[t]
    \centering
    \includegraphics[width=\linewidth]{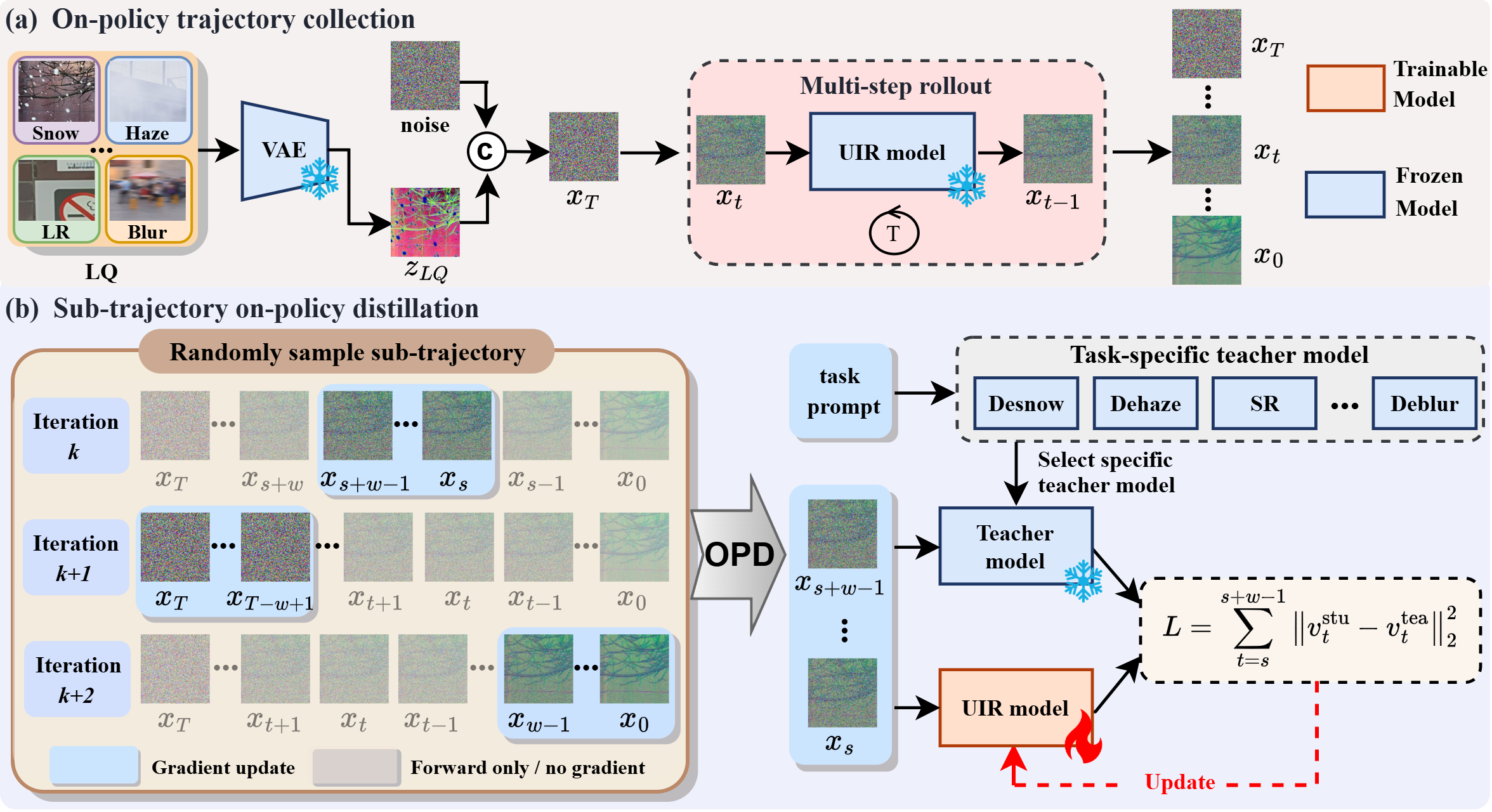}
    \vspace{-7mm}
    \caption{\textbf{The framework of SOPD}, which consists of two core stages: \textbf{a) on-policy trajectory collection} and \textbf{b) sub-trajectory on-policy distillation}. Firstly, we obtain the full denoising trajectory \(\{x_T,\ldots,x_0\}\) by rolling out the generative UIR model conditioned on the LQ image. Subsequently, we randomly sample a sub-trajectory of \(w\) consecutive denoising states \(\{x_{s+w-1},\ldots,x_s\}\) at each iteration, which enables coverage of the full trajectory over multiple iterations. We then select a frozen task-specific teacher based on the input degradation and feed the sampled denoising states into both the teacher and UIR models. We update only the UIR model parameters by minimizing the SOPD loss, which aligns their velocity predictions. Gradient computation is restricted to the sampled denoising states.
}
    \label{fig:model}
\end{figure*}

The objective of our Sub-trajectory OPD (SOPD) is to enhance generative UIR performance through on-policy post-training without modifying the model architecture, while reducing the computational cost of full trajectory optimization.
As illustrated in Fig.~\ref{fig:model}, SOPD consists of  two key components: (1) a Task-prompt-Free UIR~(TF-UIR) baseline model that generates on-policy denoising trajectories conditioned on LQ images, and (2) SOPD training that leverages task-specific teachers to supervise the unified model within randomly sampled trajectory windows. We build the TF-UIR baseline based on Qwen-Image-Edit~\cite{Qwen-Image-Edit}. Specifically, we fine-tune Qwen-Image-Edit using low-rank adaptation (LoRA) \cite{lora} with the standard flow-matching objective~\cite{lipman2022flow,Qwen-Image-Edit}, enabling it to handle diverse restoration tasks without task-specific prompts. The resulting multi-step TF-UIR model serves as the student initialization for SOPD. More details of TF-UIR are provided in \textbf{Appendix~\ref{sec:suppl:TF-UIR}}.

\subsection{Task-Specific Teacher Construction}
\label{sec:teacher}

\begin{figure}
    \centering
    \includegraphics[width=0.7\linewidth]{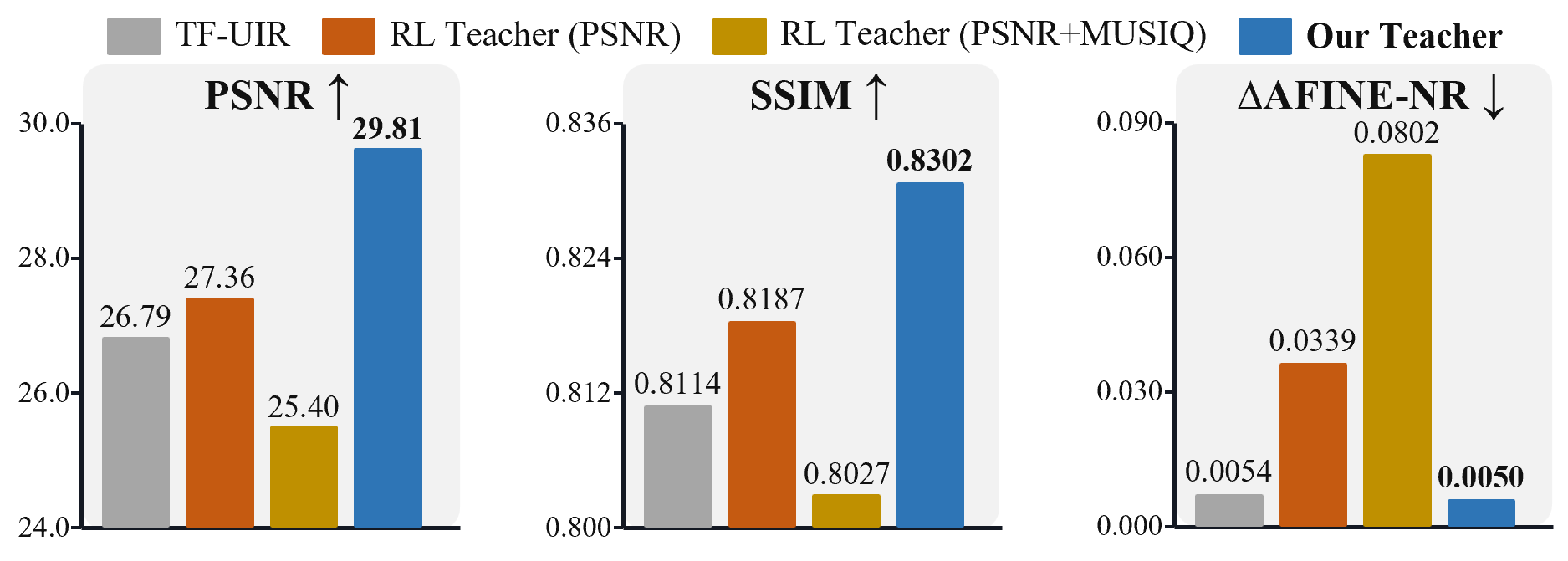}
    \vspace{-2mm}
    \caption{The deraining performance using different task-specific teacher construction strategies. $\Delta$AFINE-NR denotes the absolute deviation from the AFINE score \cite{afine} of GT.}
    \label{fig:teacherconstruction}
    \vspace{-2mm}
\end{figure}

DiffusionOPD~\cite{li2026diffusionopd} and Flow-OPD~\cite{fang2026flow} employ RL to train teacher models. However, unlike T2I generation, image restoration requires faithful recovery of image details. To examine the effectiveness of RL-based teacher construction for image restoration, we conduct experiments on the deraining task by fine-tuning TF-UIR with two reward configurations: PSNR only and PSNR+MUSIQ. As shown in Fig.~\ref{fig:teacherconstruction}, neither configuration yields substantial improvements over TF-UIR, suggesting that the effectiveness of RL-based optimization for UIR may be constrained by the restoration capabilities of the underlying model.

Motivated by this observation, we obtain task-specific restoration teachers through independent supervised fine-tuning rather than RL-based optimization. Specifically, we construct a teacher set $\mathcal{T}=\{T_{\phi_k}\}_{k=1}^{M}$, where $M$ denotes the number of restoration tasks and $T{\phi_k}$ represents the teacher model trained exclusively on the dataset of task $k$, following the same training strategy as TF-UIR. Unlike joint multi-task training, this task-specific optimization allows each teacher to focus on a single degradation, avoiding interference from other restoration tasks and thereby achieving better restoration performance on the single task.

\subsection{On-Policy Trajectory Supervision}
\label{sec:trajectory_supervision}

As described in Sec.~\ref{sec:Preliminaries}, DiffusionOPD adopts a transition-matching objective to align the predicted next states of the student and teacher models. Recent work JiT~\cite{jit} has highlighted that the choice of prediction and loss spaces can significantly affect the generative model performance. Inspired by this observation, we investigate different supervision objectives for OPD in generative UIR, including clean-image latent prediction $\hat{x}_0$, noise prediction $\hat{\epsilon}$, and velocity prediction $v$, alongside the original next-state prediction $\hat{x}_{t-1}$. As shown in Table~\ref{tab:objective_comparison}, velocity matching achieves better restoration performance than alternative objectives.

To further understand these differences, we analyze the relationships among the supervision objectives. Under linear flow interpolation $x_t=(1-r_t)x_0+r_t\epsilon$, where $x_0$ denotes the clean-image latent, $\epsilon$ represents noise, and $r_t\in[0,1]$ is the noise level, the corresponding velocity is defined as $v_t=\epsilon-x_0$. Accordingly, the clean-image latent and noise predictions can be expressed as $\hat{x}_{0}=x_t-r_tv_t$ and $\hat{\epsilon}_t=x_t+(1-r_t)v_t$, respectively; similarly, $\hat{x}_{t-1}=x_t+(r_{t-1}-r_t)v_t$. Since the student and teacher are evaluated at the same state $x_t$, their matching losses satisfy $\mathcal{L}_t^{\hat{x}_0}=r_t^2\mathcal{L}_t^v$, $\mathcal{L}_t^{\hat{\epsilon}}=(1-r_t)^2\mathcal{L}_t^v$, and $\mathcal{L}_t^{\hat{x}_{t-1}}=(r_{t-1}-r_t)^2\mathcal{L}_t^v$, where $\mathcal{L}_t^v=\|v_t^{stu}-v_t^{tea}\|_2^2$. These relationships reveal that alternative supervision objectives introduce additional scaling factors, which reweight supervision across denoising timesteps and may contribute to the observed performance differences. Therefore, we adopt velocity matching to directly align the student and teacher predictions along the student-generated trajectory:
\begin{equation}
\mathcal{L}_{\mathrm{OPD}}
=
\mathbb{E}_{\tau\sim p_{\theta}}
\left[
\sum_{t=1}^{T}
\left\|v_t^{stu}-v_t^{tea}\right\|_2^2
\right].
\label{eq:opd_velocity}
\end{equation}

\begin{table}[t]
\centering
\caption{Average performance comparison of different trajectory supervision objectives in seven image restoration tasks.}
\label{tab:objective_comparison}
\small
\setlength{\tabcolsep}{8pt}
\renewcommand{\arraystretch}{1.15}
\begin{tabular}{l|cccc}
\toprule
\textbf{Objective}
& PSNR$\uparrow$
& SSIM$\uparrow$
& LPIPS$\downarrow$ & AFINE-FR$\downarrow$ \\
\midrule
$\mathcal{L}_t^{\hat{x}_{t-1}}=||\hat{x}_{t-1}^{stu}-\hat{x}_{t-1}^{tea}||^2_2$ & 26.95 & 0.8023 & 0.1784 & -1.5662\\
$\mathcal{L}_t^{\hat{\epsilon}}=||\hat{\epsilon}^{stu}-\hat{\epsilon}^{tea}||^2_2$       & 26.68 & 0.8005 & 0.1797 & -1.5581\\
$\mathcal{L}_t^{\hat{x}_0}=||\hat{x}_{0}^{stu}-\hat{x}_{0}^{tea}||^2_2$ & 27.21 & 0.8067 & 0.1701 & -1.5964\\
\rowcolor{lightpink}$\mathcal{L}_t^{v_t}=||{v}_{t}^{stu}-{v}_{t}^{tea}||^2_2$   & 27.55 & 0.8162 & 0.1647 & -1.6231\\
\bottomrule
\end{tabular}
\end{table}

\subsection{Sub-trajectory On-Policy Distillation}
\label{sec:subtrajectory}

Full-trajectory OPD incurs substantial computational overhead from gradient computation over the entire denoising trajectory (as shown in Table~\ref{tab:sopdvsopd}). To address this limitation, we introduce SOPD, which restricts gradient computation to randomly sampled trajectory windows while preserving complete on-policy student rollouts, thereby substantially reducing training costs.

\noindent\textbf{Sampling.}
As shown in Fig.~\ref{fig:model}(a), the student first generates a complete $T$-step denoising trajectory $\tau=\{x_T,\ldots,x_0\}$ conditioned on the LQ image without gradient tracking. The resulting intermediate states provide on-policy inputs for distillation, allowing the teacher to guide the student along its own generation trajectory. To reduce the computational overhead of supervising all denoising steps at each iteration, we restrict gradient computation to a local trajectory window. Specifically, we randomly sample a starting timestep $s$ and select a sub-trajectory containing $w$ consecutive denoising states:
\begin{equation}
\mathcal{W}_s
=
\{x_{s+w-1},\ldots,x_s\},
\quad
s\sim\mathcal{U}(\{1,\ldots,T-w+1\}),
\label{eq:window_sampling}
\end{equation}
where $\mathcal{U}$ denotes the uniform distribution over valid window starting timesteps. 

\noindent\textbf{Optimization.} As shown in Fig.~\ref{fig:model}(b), we align the student's velocity predictions with those of the frozen task-specific teacher over the sampled sub-trajectory. The teacher is selected according to the input degradation, and both models receive the same LQ image and sampled denoising states. Only the teacher is additionally conditioned on the corresponding task-specific prompt, enabling it to provide specialized restoration guidance. Accordingly, the SOPD objective is formulated as
\begin{equation}
\mathcal{L}_{\mathrm{SOPD}}
=
\mathbb{E}_{\tau\sim p_{\theta},\,s\sim\mathcal{U}}
\left[
\sum_{t=s}^{s+w-1}
\left\|
v_t^{stu}
-
v_t^{tea}
\right\|_2^2
\right].
\label{eq:sopd_loss}
\end{equation}
During optimization, gradients are computed only within the sampled $w$-step window, while the remaining steps are executed without gradient tracking. By randomly sampling different windows across training iterations, SOPD enables supervision over different trajectory segments while preserving the complete on-policy rollout, substantially reducing training overhead without modifying the sampling procedure or architecture of the unified model. The detailed SOPD is provided in \textbf{Appendix~\ref{sec:suppl:SOPD}}.

\subsection{Single-step Finetuning}
\label{sec:single_step}
Although SOPD-UIR achieves strong restoration performance, its multi-step denoising process incurs considerable inference overhead. To improve inference efficiency, we further adapt multi-step SOPD-UIR into a one-step SOPD-UIR using Shortcut Models~\cite{frans2025one}. Specifically, Shortcut Models introduce an additional step-size condition $d$, enabling the model to predict velocities over varying denoising intervals. To incorporate this condition into SOPD-UIR, we extend its original timestep embedding module $e_t(\cdot)$ with a lightweight step-size embedding branch. This branch encodes $d$ using sinusoidal positional encoding~($\mathrm{PE}(\cdot)$) followed by an MLP. Its output is then added to the original timestep embedding $e_t(t)$ to obtain the final conditioning embedding $e(t,d)=e_t(t)+\mathrm{MLP}(\mathrm{PE}(d))$, which jointly encodes both conditions.

Furthermore, since the multi-step SOPD-UIR already achieves effective restoration, we leverage its velocity predictions to provide restoration-oriented supervision for single-step fine-tuning. Specifically, we replace standard flow-matching target~($\epsilon-x_0$) with the velocity predictions of the pre-trained SOPD-UIR model, which provides a more informative restoration-oriented guidance. Combined with the self-consistency objective ($\mathcal{L}_{\mathrm{SC}}$) in Shortcut training, the overall training objective is formulated as:
\begin{equation}
\mathcal{L}_{\mathrm{Shortcut}}
=
\left\|
v_{\theta}
-
\operatorname{sg}\left(v_{\mathrm{multi}}\right)
\right\|_2^2
+
\mathcal{L}_{\mathrm{SC}}.
\label{eq:shortcut_total}
\end{equation}
Here, $v_{\theta}$ and $v_{\mathrm{multi}}$ denote the velocity predictions of the single-step SOPD-UIR and the frozen multi-step SOPD-UIR, respectively, and $\operatorname{sg}(\cdot)$ denotes the stop-gradient operation. During inference, we set $d=1$, allowing the fine-tuned model to restore degraded images in a single denoising step. More details~(\eg,  $\mathcal{L}_{\mathrm{SC}}$ and training details) can be found in \textbf{Appendix~\ref{sec:suppl:single}}.
\section{Experiment}
\label{sec:Experiment}

\subsection{Experimental Setup}

\noindent\textbf{Training Datasets.} We train our SOPD-UIR model on a diverse collection of datasets covering seven restoration tasks: image deblurring, image desnowing, low-light image enhancement, image denoising, image deraining, image dehazing, and image super-resolution. For image deblurring, the training data are drawn from GoPro~\cite{gopro} and RealBlur~\cite{rim2020realblur}, while Snow100K~\cite{liu2018desnownet} and the snow subset of WeatherBench~\cite{guan2025weatherbench} are used for image desnowing. The low-light image enhancement training data include UHD-LL~\cite{uhdll} and LSRW~\cite{hai2023r2rnet}. For denoising, we combine Div2K~\cite{div2k} and SIDD~\cite{sidd}: Gaussian noise is added to clean Div2K images to generate paired noisy-clean training data, whereas SIDD provides real-world noisy observations. The deraining data incorporate Rain13K~\cite{msfnet}, FoundIR~\cite{li2025foundir}, RainDS-real~\cite{rainds}, RainDrop~\cite{jin2024raindropclarity}, RealRain-1K~\cite{RealRain-1K}, and UAV-Rain1k~\cite{uav-rain1k}. For image dehazing, we use the haze subset of WeatherBench~\cite{guan2025weatherbench}. For super-resolution, we randomly crop 30,000 high-resolution patches of size \(512\times512\) from LSDIR~\cite{li2023lsdir} and generate paired low- and high-resolution training data through the Real-ESRGAN degradation pipeline~\cite{wang2021realesrgan}. Further details on dataset composition are provided in \textbf{Appendix~\ref{sec:suppl:dataset}}.

\noindent\textbf{Testing Datasets.} We evaluate the proposed method on a collection of benchmark datasets spanning all seven restoration tasks. For image deblurring, we conduct evaluations on GoPro~\cite{gopro}, RealBlur~\cite{rim2020realblur}, and UHD-Blur~\cite{uhdblurhaze}. Desnowing performance is assessed using the snow subset of WeatherBench~\cite{guan2025weatherbench}. For low-light image enhancement, we consider UHD-LL~\cite{uhdll} and LSRW~\cite{hai2023r2rnet}. Denoising performance is measured on the Mobile AI 2021 camera image denoising dataset (MAI 2021)~\cite{ignatov2021fast}. For deraining, we benchmark our method against RealRain-1K~\cite{RealRain-1K} and UAV-Rain1k~\cite{uav-rain1k}. Dehazing is evaluated on both the haze subset of WeatherBench~\cite{guan2025weatherbench} and NH-Haze~\cite{ancuti2020nh}. Finally, for super-resolution, we report results on RealSR~\cite{realsr} and DRealSR~\cite{drealsr}. Together, these benchmarks provide a comprehensive assessment of the proposed unified model across diverse degradation types and evaluation scenarios. 

\noindent\textbf{Implementation Details.} We adopt Qwen-image-Edit~\cite{wu2025qwen} as the backbone model for SOPD-UIR. The multi-step TF-UIR is trained for 25,000 iterations with a batch size of 32 and a learning rate of $5\times10^{-5}$. The inference trajectory is set to 40 steps. To provide task-specific supervision for OPD, we train a separate teacher model for each restoration task. Except for the task-specific training datasets, all teacher models follow the same training paradigm and hyperparameter settings as the multi-step TF-UIR. Moreover, we train SOPD for 300 iterations with a batch size of 32, a learning rate of \(3\times10^{-4}\), and a sub-trajectory window size of \(w=5\). SOPD-UIR-s1 is trained for 5000 iterations with a batch size of 32 and a learning rate of $5\times10^{-5}$. All models are trained on 8 NVIDIA A800 GPUs and fine-tuned using LoRA with a rank of 8. 

\begin{figure}[t]
    \centering
    \includegraphics[width=0.7\linewidth]{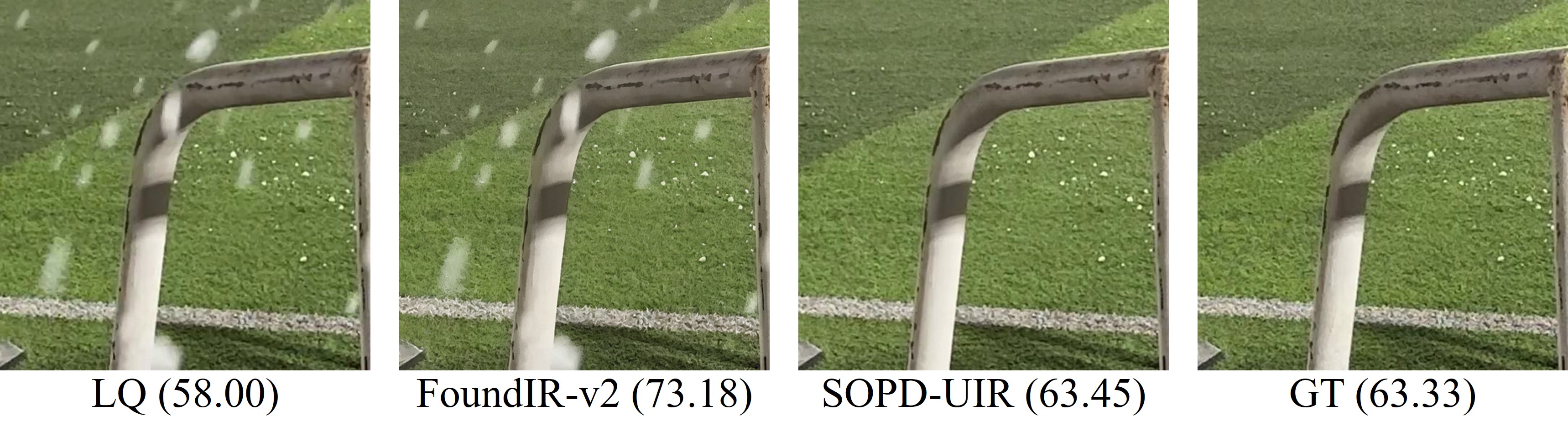}
    \vspace{-2mm}
    \caption{Higher NR-IQA scores do not always indicate better restoration. ($\cdot$) denotes the MUSIQ score.}
    \label{fig:musiq}
\end{figure}

\begin{table*}[t]
\centering
\small
\caption{Average performance comparison of SOPD-UIR with the baseline~(TF-UIR) and task prompt-based variant~(TF-UIR w/ Prompt) across seven tasks. SOPD-UIR-s1 and TF-UIR-s1 denote the single-step variants of SOPD-UIR and TF-UIR, respectively. The~$\Delta$ columns indicate deviations from GT NR-IQA scores~(reported in the GT row). Best and second-best results are highlighted in \sopdbest{Red} and \sopdsecond{Blue}.}
\label{tab:base_model_comparison}
\resizebox{\textwidth}{!}{%
\begin{tabular}{l*{9}{c}}
\toprule
\textbf{Method}
& PSNR$\uparrow$ & SSIM$\uparrow$ & LPIPS$\downarrow$
& FID$\downarrow$ & DISTS$\downarrow$
& AFINE-FR$\downarrow$
& $\Delta$MUSIQ$\downarrow$
& $\Delta$MANIQA$\downarrow$
& $\Delta$AFINE-NR$\downarrow$\\
\midrule
TF-UIR
& 26.5171 & 0.7994 & 0.1806 & 38.6915 & 0.1124
& -1.5527 & 2.6905 & \sopdsecond{0.0177} & 0.0515 \\
TF-UIR w/ Prompt
& 27.1168 & 0.8039 & 0.1744 & \sopdsecond{36.8179} & \sopdsecond{0.1094}
& -1.5814 & 2.5460 & \sopdbest{0.0129} & 0.0488 \\
\rowcolor{lightpink}SOPD-UIR
& \sopdbest{27.5544} & \sopdsecond{0.8162} & \sopdbest{0.1647} & \sopdbest{35.6037} & \sopdbest{0.1035}
& \sopdbest{-1.6231} & \sopdbest{1.7923} & 0.0212 & 0.0360 \\
\midrule
TF-UIR-s1
& 26.6217 & 0.8060 & 0.1855 & 42.8157 & 0.1237
& -1.5486 & 2.4037 & 0.0379 & \sopdbest{0.0325} \\
\rowcolor{lightpink}SOPD-UIR-s1
& \sopdsecond{27.4648} & \sopdbest{0.8165} & \sopdsecond{0.1741} & 40.9515 & 0.1166
& \sopdsecond{-1.5925} & \sopdsecond{2.0344} & 0.0403 & \sopdsecond{0.0338} \\
\midrule
Teacher
& 27.7669 & 0.8122 & 0.1642 & 34.7354 & 0.1023
& -1.6535 & 2.0609 & 0.0090 & 0.0399 \\
\midrule
GT
& -- & -- & -- & -- & --
& -- & 54.8307 & 0.5755 & -0.8494 \\
\bottomrule
\end{tabular}%
}
\end{table*}

\begin{table*}[t]
\centering
\small
\setlength{\tabcolsep}{2pt}
\renewcommand{\arraystretch}{1.12}
\caption{Quantitative comparison on seven image restoration tasks and their mean. SOPD-UIR-s1 means the one-step SOPD-UIR. The best and second-best results are highlighted in \sopdbest{Red} and \sopdsecond{Blue}, respectively. The three $\Delta$ columns report gaps to the GT no-reference scores. For reference, the GT row reports the corresponding NR-IQA scores of the GT images. {\sethlcolor{avgblue}\hl{The yellow-shaded table is the average performance.}}}
\label{tab:aioir_two_datasets}
\colorlet{avgshade}{avgblue}
\resizebox{\textwidth}{!}{%
\begin{tabular}{
  >{\raggedright\arraybackslash}m{2.15cm}
  *{9}{>{\columncolor{avgshade}}c}
  *{9}{c}
}
\toprule
\multirow{2}{*}{\textbf{Method}}
& \multicolumn{9}{>{\columncolor{avgblue}}c}{
    \textbf{Average performance across seven tasks}}
& \multicolumn{9}{c}{Deblurring} \\
\cmidrule(lr){2-10} \cmidrule(lr){11-19}
& PSNR$\uparrow$ & SSIM$\uparrow$ & LPIPS$\downarrow$ & FID$\downarrow$ & DISTS$\downarrow$ & AFINE-FR$\downarrow$ & $\Delta$MUSIQ$\downarrow$ & $\Delta$MANIQA$\downarrow$ & $\Delta$AFINE-NR$\downarrow$
& PSNR$\uparrow$ & SSIM$\uparrow$ & LPIPS$\downarrow$ & FID$\downarrow$ & DISTS$\downarrow$ & AFINE-FR$\downarrow$ & $\Delta$MUSIQ$\downarrow$ & $\Delta$MANIQA$\downarrow$ & $\Delta$AFINE-NR$\downarrow$ \\
\midrule
PromptIR
& 20.6812 & 0.7297 & 0.3909 & 93.5915 & 0.2399 & -0.6912 & 14.5788 & 0.0989 & 0.1283
& 25.0585 & 0.8089 & 0.2748 & 38.4451 & 0.1830 & -0.8725 & 22.4406 & 0.1885 & 0.1587 \\
DiffUIR
& 22.8089 & 0.7496 & 0.3639 & 93.5514 & 0.2238 & -0.7075 & 10.9558 & 0.0993 & 0.1303
& 28.6662 & 0.8533 & 0.2031 & 23.7747 & 0.1398 & -1.3797 & 14.0215 & 0.1562 & 0.0924 \\
UniRestore
& 22.0362 & 0.7359 & 0.3567 & 99.8367 & 0.2194 & -0.7815 & 8.6208 & 0.0755 & 0.1152
& 25.3348 & 0.7787 & 0.2163 & 31.1769 & 0.1402 & -1.3674 & 5.8396 & 0.0535 & 0.0716 \\
DA-CLIP
& 23.3664 & 0.7627 & 0.3383 & 83.9224 & 0.2036 & -0.7687 & 11.6213 & 0.0895 & 0.1457
& 25.2726 & 0.8086 & 0.1979 & 23.7791 & 0.1341 & -1.2746 & 12.8738 & 0.1190 & 0.1308 \\
FoundIR-v2
& 22.3142 & 0.7143 & 0.3441 & 75.1872 & 0.2131 & -1.0362 & 6.1943 & \sopdsecond{0.0280} & 0.0560
& 25.5924 & 0.7812 & 0.2180 & 24.9531 & 0.1457 & -1.3970 & \sopdbest{1.3192} & 0.0411 & 0.0366 \\
FLUX-IR
& 18.1591 & 0.6289 & 0.4170 & 109.2017 & 0.2485 & -0.5450 & 9.1741 & 0.0700 & 0.1213
& 19.1898 & 0.6524 & 0.3313 & 49.0651 & 0.1887 & -0.9716 & 4.9433 & 0.0735 & 0.0597 \\
FAPE-IR
& 24.0874 & 0.7904 & 0.2592 & 63.2754 & 0.1650 & -1.2645 & 6.9915 & 0.0736 & 0.0582
& 28.6192 & 0.8414 & 0.1499 & 16.1111 & 0.1002 & -1.5882 & 8.2006 & 0.0778 & 0.0554 \\
\rowcolor{lightpink}SOPD-UIR
& \sopdbest{27.5544} & \sopdsecond{0.8162} & \sopdbest{0.1647} & \sopdbest{35.6037} & \sopdbest{0.1035} & \sopdbest{-1.6231} & \sopdbest{1.7923} & \sopdbest{0.0212} & \sopdsecond{0.0360}
& \sopdsecond{30.0766} & \sopdsecond{0.8803} & \sopdbest{0.0880} & \sopdbest{7.4052} & \sopdbest{0.0610} & \sopdbest{-1.8790} & \sopdsecond{1.8397} & \sopdbest{0.0095} & \sopdsecond{0.0205} \\
\rowcolor{lightpink}SOPD-UIR-s1
& \sopdsecond{27.4648} & \sopdbest{0.8165} & \sopdsecond{0.1741} & \sopdsecond{40.9515} & \sopdsecond{0.1166} & \sopdsecond{-1.5925} & \sopdsecond{2.0344} & 0.0403 & \sopdbest{0.0338}
& \sopdbest{30.0885} & \sopdbest{0.8833} & \sopdsecond{0.1003} & \sopdsecond{9.8432} & \sopdsecond{0.0730} & \sopdsecond{-1.8364} & 2.1239 & \sopdsecond{0.0360} & \sopdbest{0.0098} \\
\midrule
GT
& -- & -- & -- & -- & -- & -- & 54.8307 & 0.5755 & -0.8494
& -- & -- & -- & -- & -- & -- & 53.3920 & 0.5935 & -0.9340 \\
\noalign{\globalcolorstrue\colorlet{avgshade}{white}}
\midrule
\midrule
\multirow{2}{*}{\textbf{Method}}
& \multicolumn{9}{c}{Dehazing}
& \multicolumn{9}{c}{Low-light enhancement} \\
\cmidrule(lr){2-10} \cmidrule(lr){11-19}
& PSNR$\uparrow$ & SSIM$\uparrow$ & LPIPS$\downarrow$ & FID$\downarrow$ & DISTS$\downarrow$ & AFINE-FR$\downarrow$ & $\Delta$MUSIQ$\downarrow$ & $\Delta$MANIQA$\downarrow$ & $\Delta$AFINE-NR$\downarrow$
& PSNR$\uparrow$ & SSIM$\uparrow$ & LPIPS$\downarrow$ & FID$\downarrow$ & DISTS$\downarrow$ & AFINE-FR$\downarrow$ & $\Delta$MUSIQ$\downarrow$ & $\Delta$MANIQA$\downarrow$ & $\Delta$AFINE-NR$\downarrow$ \\
\midrule
PromptIR
& 15.4402 & 0.6098 & 0.5026 & 143.1799 & 0.3285 & 0.0574 & 12.8823 & 0.1032 & 0.2003
& 11.0850 & 0.5132 & 0.5528 & 88.2830 & 0.3234 & -0.3751 & 23.4807 & 0.0620 & 0.1066 \\
DiffUIR
& 14.4570 & 0.5903 & 0.5334 & 145.7776 & 0.3629 & 0.0391 & 13.2882 & 0.0901 & 0.1581
& 18.4407 & 0.5650 & 0.5226 & 103.7374 & 0.2608 & 0.4068 & 17.7446 & 0.1148 & 0.3297 \\
UniRestore
& 15.8911 & 0.6145 & 0.4944 & 149.1789 & 0.2957 & 0.1181 & 10.7237 & 0.1134 & 0.2135
& 11.8707 & 0.5717 & 0.4942 & 96.7967 & 0.2776 & -0.4074 & 21.1745 & 0.0531 & 0.1409 \\
DA-CLIP
& 15.9710 & 0.6147 & 0.4944 & 139.9272 & 0.3137 & 0.0979 & 11.8565 & 0.1056 & 0.2154
& 19.5023 & 0.6871 & 0.3800 & 62.8158 & 0.1915 & -0.4666 & 14.1572 & 0.0674 & 0.2208 \\
FoundIR-v2
& 17.1499 & 0.6033 & 0.4671 & 102.2056 & 0.2908 & -0.5825 & 4.0750 & \sopdsecond{0.0098} & \sopdbest{0.0015}
& 13.5706 & 0.6315 & 0.3755 & 61.7912 & 0.2385 & -0.9158 & 4.6248 & \sopdsecond{0.0151} & 0.0753 \\
FLUX-IR
& 12.0020 & 0.5497 & 0.5599 & 159.3154 & 0.3369 & 0.2781 & 8.7016 & 0.1020 & 0.1702
& 14.3904 & 0.6057 & 0.4508 & 78.6959 & 0.2127 & -0.4410 & 10.9224 & 0.0533 & 0.1700 \\
FAPE-IR
& 16.5222 & 0.6280 & 0.4771 & 129.4568 & 0.3066 & -0.3940 & 9.6122 & 0.0946 & 0.1043
& 16.8030 & 0.7481 & 0.2765 & 47.8016 & 0.1491 & -1.3415 & 9.1036 & 0.0494 & \sopdbest{0.0163} \\
\rowcolor{lightpink}SOPD-UIR
& \sopdsecond{22.2157} & \sopdbest{0.7087} & \sopdbest{0.2349} & \sopdbest{60.0636} & \sopdbest{0.1452} & \sopdbest{-1.2668} & \sopdbest{0.1604} & \sopdbest{0.0007} & 0.0636
& \sopdbest{22.4773} & \sopdsecond{0.8028} & \sopdbest{0.1914} & \sopdbest{34.1435} & \sopdbest{0.1040} & \sopdbest{-1.6140} & \sopdsecond{3.8616} & \sopdbest{0.0136} & \sopdsecond{0.0326} \\
\rowcolor{lightpink}SOPD-UIR-s1
& \sopdbest{22.2754} & \sopdsecond{0.7083} & \sopdsecond{0.2644} & \sopdsecond{71.0379} & \sopdsecond{0.1707} & \sopdsecond{-1.1823} & \sopdsecond{1.8939} & 0.0491 & \sopdsecond{0.0366}
& \sopdsecond{22.2882} & \sopdbest{0.8047} & \sopdsecond{0.1939} & \sopdsecond{41.0899} & \sopdsecond{0.1197} & \sopdsecond{-1.5898} & \sopdbest{2.7900} & 0.0495 & 0.0425 \\
\midrule
GT
& -- & -- & -- & -- & -- & -- & 58.1088 & 0.6192 & -0.8016
& -- & -- & -- & -- & -- & -- & 62.7116 & 0.5956 & -0.9427 \\
\midrule
\multirow{2}{*}{\textbf{Method}}
& \multicolumn{9}{c}{Denoising}
& \multicolumn{9}{c}{Deraining} \\
\cmidrule(lr){2-10} \cmidrule(lr){11-19}
& PSNR$\uparrow$ & SSIM$\uparrow$ & LPIPS$\downarrow$ & FID$\downarrow$ & DISTS$\downarrow$ & AFINE-FR$\downarrow$ & $\Delta$MUSIQ$\downarrow$ & $\Delta$MANIQA$\downarrow$ & $\Delta$AFINE-NR$\downarrow$
& PSNR$\uparrow$ & SSIM$\uparrow$ & LPIPS$\downarrow$ & FID$\downarrow$ & DISTS$\downarrow$ & AFINE-FR$\downarrow$ & $\Delta$MUSIQ$\downarrow$ & $\Delta$MANIQA$\downarrow$ & $\Delta$AFINE-NR$\downarrow$ \\
\midrule
PromptIR
& 26.8987 & 0.8729 & 0.2175 & 22.3481 & 0.1207 & -1.6479 & 6.4976 & 0.0345 & 0.0473
& 19.8356 & 0.7455 & 0.4582 & 145.0818 & 0.2940 & -0.8266 & 2.7699 & \sopdbest{0.0003} & 0.0538 \\
DiffUIR
& 28.1031 & 0.9138 & 0.1810 & 25.8999 & 0.1054 & -1.6874 & 3.5890 & \sopdsecond{0.0166} & \sopdbest{0.0212}
& 19.4090 & 0.7403 & 0.4583 & 140.9067 & 0.2922 & -0.8195 & 4.6088 & \sopdsecond{0.0049} & 0.0269 \\
UniRestore
& 32.4150 & 0.9085 & 0.1663 & 38.2306 & 0.1051 & -1.7098 & \sopdbest{0.4845} & \sopdbest{0.0083} & 0.0526
& 19.9962 & 0.7087 & 0.5182 & 153.5957 & 0.3214 & -0.5146 & 4.7106 & 0.0189 & 0.0761 \\
DA-CLIP
& 32.8793 & 0.8949 & 0.1838 & 25.7098 & 0.1033 & -1.6747 & 4.5220 & 0.0207 & 0.0612
& 20.5151 & 0.7637 & 0.4106 & 123.5855 & 0.2660 & -0.9207 & 4.2129 & 0.0064 & 0.0392 \\
FoundIR-v2
& 30.6765 & 0.8805 & 0.1582 & 21.5517 & 0.0936 & -1.7855 & 6.1208 & 0.0431 & 0.0351
& 20.5874 & 0.7191 & 0.4157 & 110.9180 & 0.2577 & -0.9615 & 6.1572 & 0.0263 & 0.0435 \\
FLUX-IR
& 25.1516 & 0.7409 & 0.2680 & 75.2458 & 0.1956 & -0.8454 & 17.0237 & 0.1079 & 0.2015
& 16.7585 & 0.5704 & 0.5604 & 154.8071 & 0.3432 & -0.3840 & 8.0907 & 0.0323 & 0.0340 \\
FAPE-IR
& 31.3007 & \sopdbest{0.9275} & \sopdbest{0.0889} & 18.9828 & \sopdsecond{0.0587} & \sopdbest{-1.8687} & \sopdsecond{1.7939} & 0.0212 & \sopdsecond{0.0291}
& 22.1913 & 0.7674 & 0.3615 & 96.2540 & 0.2417 & -1.0920 & 3.2430 & 0.0122 & 0.0455 \\
\rowcolor{lightpink}SOPD-UIR
& \sopdbest{36.0387} & \sopdsecond{0.9260} & \sopdsecond{0.1046} & \sopdbest{14.0655} & \sopdbest{0.0575} & -1.8474 & 3.2846 & 0.0315 & 0.0457
& \sopdbest{28.1589} & \sopdbest{0.8196} & \sopdbest{0.1356} & \sopdbest{30.8369} & \sopdbest{0.0889} & \sopdbest{-1.8139} & \sopdsecond{0.1278} & 0.0118 & \sopdbest{0.0007} \\
\rowcolor{lightpink}SOPD-UIR-s1
& \sopdsecond{35.2039} & 0.9227 & 0.1063 & \sopdsecond{18.4825} & 0.0594 & \sopdsecond{-1.8550} & 3.1747 & 0.0168 & 0.0400
& \sopdsecond{28.0418} & \sopdsecond{0.8069} & \sopdsecond{0.1444} & \sopdsecond{38.1100} & \sopdsecond{0.1019} & \sopdsecond{-1.7536} & \sopdbest{0.0354} & 0.0238 & \sopdsecond{0.0077} \\
\midrule
GT
& -- & -- & -- & -- & -- & -- & 52.7857 & 0.5315 & -0.8548
& -- & -- & -- & -- & -- & -- & 49.1868 & 0.5428 & -0.8242 \\
\midrule
\multirow{2}{*}{\textbf{Method}}
& \multicolumn{9}{c}{Desnowing}
& \multicolumn{9}{c}{RealSR} \\
\cmidrule(lr){2-10} \cmidrule(lr){11-19}
& PSNR$\uparrow$ & SSIM$\uparrow$ & LPIPS$\downarrow$ & FID$\downarrow$ & DISTS$\downarrow$ & AFINE-FR$\downarrow$ & $\Delta$MUSIQ$\downarrow$ & $\Delta$MANIQA$\downarrow$ & $\Delta$AFINE-NR$\downarrow$
& PSNR$\uparrow$ & SSIM$\uparrow$ & LPIPS$\downarrow$ & FID$\downarrow$ & DISTS$\downarrow$ & AFINE-FR$\downarrow$ & $\Delta$MUSIQ$\downarrow$ & $\Delta$MANIQA$\downarrow$ & $\Delta$AFINE-NR$\downarrow$ \\
\midrule
PromptIR
& 22.2516 & 0.7929 & 0.2472 & 131.8373 & 0.1671 & -1.2773 & 5.3158 & 0.0620 & 0.0759
& 24.1988 & 0.7645 & 0.4833 & 85.9656 & 0.2629 & 0.1037 & 28.6649 & 0.2415 & 0.2552 \\
DiffUIR
& 22.9525 & 0.7945 & 0.2394 & 135.3227 & 0.1667 & -1.3288 & \sopdsecond{2.3940} & 0.0409 & 0.0610
& \sopdbest{27.6340} & \sopdsecond{0.7899} & 0.4098 & 79.4407 & 0.2391 & -0.1833 & 21.0444 & 0.2719 & 0.2231 \\
UniRestore
& 22.3340 & 0.7860 & 0.2468 & 150.7292 & 0.1773 & -1.3534 & \sopdbest{1.2023} & 0.0292 & \sopdbest{0.0348}
& 26.4118 & 0.7835 & 0.3604 & 79.1486 & 0.2183 & -0.2360 & 16.2106 & 0.2518 & 0.2170 \\
DA-CLIP
& 23.0605 & 0.7953 & 0.2348 & 126.0911 & 0.1599 & -1.2724 & 5.3743 & 0.0619 & 0.0872
& 26.3643 & 0.7748 & 0.4667 & 85.5483 & 0.2566 & 0.1303 & 28.3523 & 0.2458 & 0.2652 \\
FoundIR-v2
& 23.2325 & 0.7035 & 0.3724 & 138.5502 & 0.2248 & -0.6390 & 13.8452 & 0.0507 & 0.1664
& 25.3900 & 0.6807 & 0.4016 & 66.3404 & 0.2403 & -0.9718 & 7.2176 & \sopdbest{0.0097} & 0.0333 \\
FLUX-IR
& 17.2437 & 0.6708 & 0.3347 & 159.9414 & 0.2244 & -0.7036 & 4.9383 & 0.0810 & 0.1154
& 22.3778 & 0.6126 & 0.4139 & 87.3415 & 0.2382 & -0.7478 & 9.5989 & \sopdsecond{0.0397} & 0.0986 \\
FAPE-IR
& 26.2322 & \sopdbest{0.8219} & 0.1727 & 70.8737 & 0.1190 & -1.5251 & 3.6280 & 0.0505 & \sopdsecond{0.0457}
& \sopdsecond{26.9435} & \sopdbest{0.7987} & 0.2878 & 63.4476 & \sopdsecond{0.1796} & -1.0418 & 13.3589 & 0.2094 & 0.1109 \\
\rowcolor{lightpink}SOPD-UIR
& \sopdsecond{27.5814} & 0.8090 & \sopdbest{0.1386} & \sopdbest{43.5424} & \sopdbest{0.0964} & \sopdbest{-1.6095} & 2.8074 & \sopdsecond{0.0162} & 0.0663
& 26.3319 & 0.7670 & \sopdbest{0.2596} & \sopdsecond{59.1690} & \sopdbest{0.1717} & \sopdsecond{-1.3313} & \sopdsecond{0.4645} & 0.0653 & \sopdbest{0.0227} \\
\rowcolor{lightpink}SOPD-UIR-s1
& \sopdbest{27.8399} & \sopdsecond{0.8185} & \sopdsecond{0.1444} & \sopdsecond{49.4438} & \sopdsecond{0.1100} & \sopdsecond{-1.5717} & 3.8259 & \sopdbest{0.0039} & 0.0760
& 26.5161 & 0.7713 & \sopdsecond{0.2647} & \sopdbest{58.6531} & 0.1812 & \sopdbest{-1.3589} & \sopdbest{0.3973} & 0.1033 & \sopdsecond{0.0239} \\
\midrule
GT
& -- & -- & -- & -- & -- & -- & 50.5060 & 0.5684 & -0.6792
& -- & -- & -- & -- & -- & -- & 57.1242 & 0.5778 & -0.9090 \\
\bottomrule
\end{tabular}
}
\end{table*}

\noindent\textbf{Evaluation Metrics.} Following~\cite{fapeir}, we evaluate restoration fidelity using PSNR and SSIM, perceptual similarity using LPIPS~\cite{lpips} and DISTS~\cite{dists}, and distributional similarity using FID~\cite{fid}. We additionally report AFINE-FR~\cite{afine} for full-reference quality assessment and employ MUSIQ~\cite{musiq}, MANIQA~\cite{maniqa}, and AFINE-NR~\cite{afine} as no-reference image quality assessment (NR-IQA) metrics. However, favorable NR-IQA scores do not necessarily indicate faithful restoration, as these metrics may reward visually plausible hallucinations without accounting for content consistency with the HQ image, as shown in Fig.~\ref{fig:musiq}. Therefore, following~\cite{kong2026harnessir}, we report the absolute differences, denoted by $\Delta$, between the NR-IQA scores of the restored and corresponding GT images. Smaller $\Delta$ values indicate less deviation from GT scores.

\noindent\textbf{Compared Methods.} We compare our method with representative regression-based and diffusion-based UIR methods, including PromptIR~\cite{PromptIR}, DA-CLIP~\cite{DA-CLIP}, DiffUIR~\cite{diffuir}, UniRestore~\cite{unirestore}, FLUX-IR~\cite{fluxir}, FoundIR-v2~\cite{foundirv2}, and FAPE-IR~\cite{fapeir}. These methods represent diverse design paradigms for addressing multiple image restoration tasks within a unified framework. 

\subsection{Experimental Results}

\noindent\textbf{Comparison with Baseline Model.} 
Table~\ref{tab:base_model_comparison} presents the average performance of SOPD-UIR, the baseline TF-UIR, and its task prompt-based variant across seven image restoration tasks, with task-specific teachers included as a reference. For a fair comparison, all methods use identical initial noise for the same input. We see that SOPD-UIR substantially improves upon TF-UIR and outperforms its prompt-based variant on most full-reference and no-reference metrics. Compared with TF-UIR, SOPD-UIR achieves a PSNR of 27.5544 dB, improving by 1.0373 dB, while reducing LPIPS from 0.1806 to 0.1647, FID from 38.6915 to 35.6037, and $\Delta$MUSIQ from 2.6905 to 1.7923. Furthermore, SOPD-UIR outperforms TF-UIR w/ Prompt by 0.4376 dB in PSNR, while reducing FID and $\Delta$AFINE-NR by 1.2142 and 0.0128, respectively. Notably, the PSNR gap to the task-specific teachers narrows from 1.2486 dB to 0.2125 dB. These results demonstrate that SOPD effectively enhances unified restoration performance and substantially reduces the gap with task-specific models. Second, the benefits of SOPD also carry over to the single-step setting. Compared with TF-UIR-s1, SOPD-UIR-s1 improves PSNR from 26.6217 dB to 27.4648 dB and SSIM from 0.8060 to 0.8165, while reducing LPIPS from 0.1855 to 0.1741, demonstrating gains in both  fidelity and perceptual quality under single-step inference.

\noindent\textbf{Comparison with State-of-the-Arts.} Table \ref{tab:aioir_two_datasets} presents a quantitative comparison of SOPD-UIR and SOPD-UIR-s1 with existing state-of-the-art methods across seven image restoration tasks. For full-reference metrics, SOPD-UIR achieves the best average performance in PSNR (27.5544 dB), LPIPS (0.1647), FID (35.6037), DISTS (0.1035) and AFINE-FR (-1.6231), demonstrating its strong ability to recover image content. In particular, on the deraining task, SOPD-UIR achieves a PSNR of 28.1589 dB, while reducing LPIPS and FID to 0.1356 and 30.8369, respectively. Similar improvements are observed in dehazing, low-light enhancement, and deblur tasks, further highlighting its effectiveness across diverse degradations. For no-reference metrics, SOPD-UIR achieves the smallest average $\Delta$MUSIQ (1.7923) and $\Delta$MANIQA (0.0212), with quality scores closer to those of the GT images. These results demonstrate that SOPD-UIR achieves high reconstruction fidelity while maintaining favorable perceptual quality. Moreover, SOPD-UIR-s1 maintains competitive restoration performance, achieving an average PSNR of 27.4648 dB and the best average SSIM of 0.8165, while attaining the lowest $\Delta$AFINE-NR (0.0338) and the second-lowest $\Delta$MUSIQ (2.0344). These results validate the effectiveness of SOPD strategy in improving restoration quality across diverse tasks, while demonstrating that its performance gains can be largely retained after single-step distillation.

\begin{figure*}[t]
    \centering
    \includegraphics[width=\linewidth]{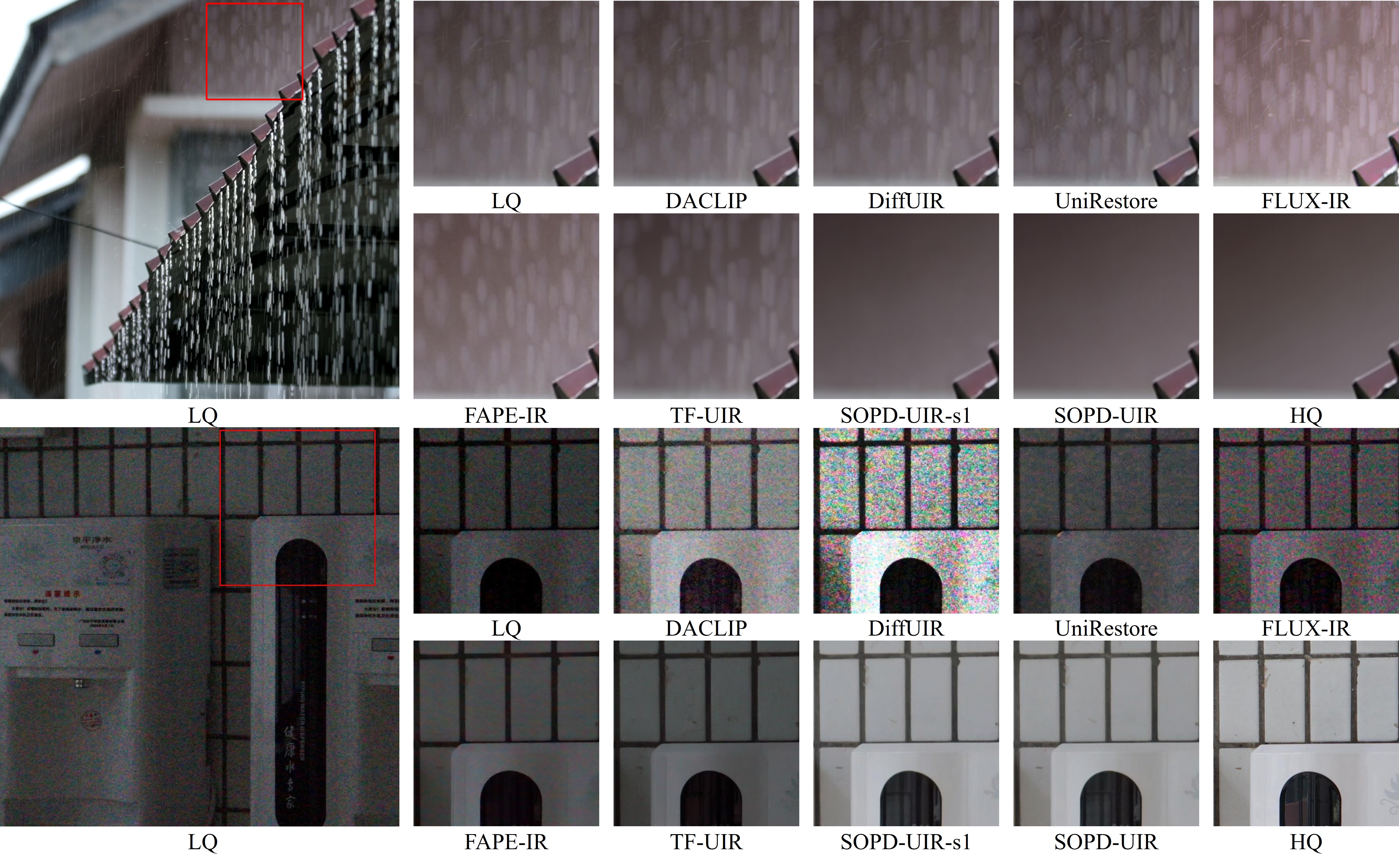}
    \vspace{-8mm}
    \caption{Visual comparisons with state-of-the-art UIR methods on deraining (top) and low-light enhancement (bottom). Our SOPD-UIR and its one-step variant achieves more effective degradation removal.}
    \label{fig:visualresults}
\end{figure*}

\noindent\textbf{Qualitative Comparisons.} The visual comparisons are presented in Fig.~\ref{fig:visualresults}. Compared with the baseline TF-UIR, SOPD-UIR produces cleaner restorations with more effective degradation removal. This advantage is also evident when compared with other UIR methods. In the first example, SOPD-UIR more effectively removes the out-of-focus rain artifacts in the highlighted region, whereas competing methods, such as FAPE-IR, leave noticeable residual rain artifacts. In the second example, the input image suffers from both noise and low illumination. In this challenging scenario, competing methods struggle to simultaneously suppress noise and enhance illumination, whereas SOPD-UIR effectively handles both degradations. The single-step results further show that SOPD-UIR-s1 retains visual advantages over the corresponding baseline TF-UIR, demonstrating that the benefits of SOPD carry over to single-step restoration. Overall, these qualitative comparisons demonstrate the effectiveness of SOPD in improving restoration quality across both multi-step and single-step settings. Additional visual comparisons are provided in \textbf{Appendix~\ref{sec:suppl:visual}}.

\begin{figure}[t]
    \centering
    \includegraphics[width=0.9\linewidth]{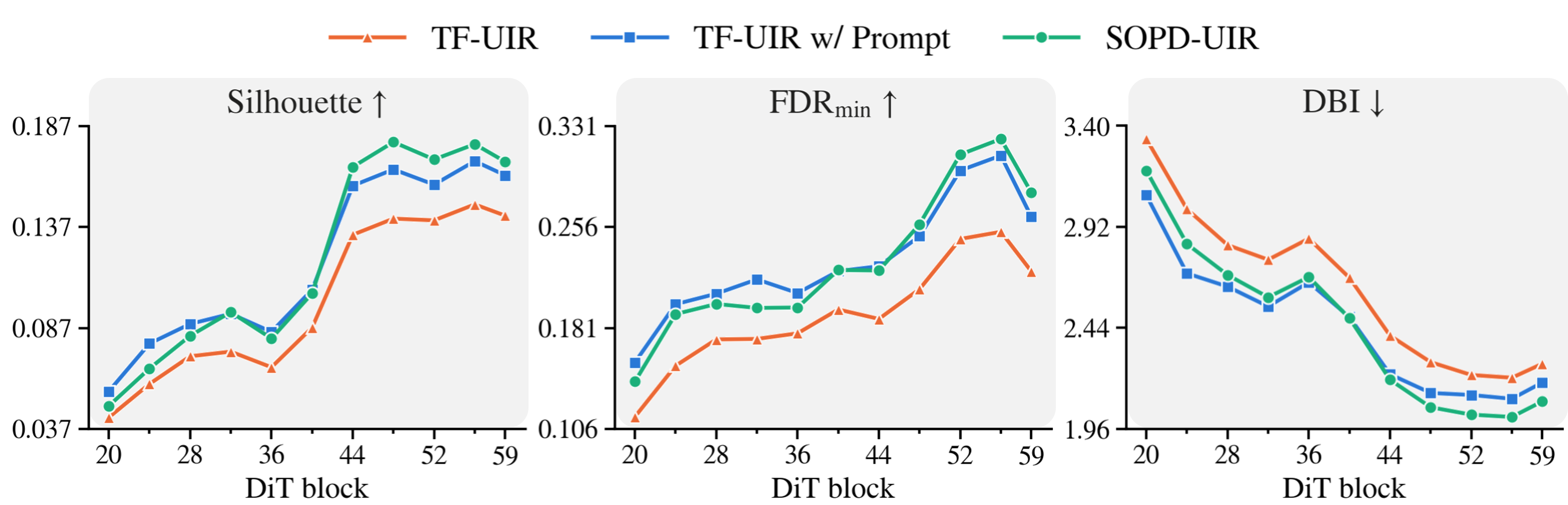}
    \vspace{-2mm}
    \caption{Separability analysis of DiT features from TF-UIR, TF-UIR w/ Prompt, and SOPD-UIR.}
    \label{fig:analysis}
\end{figure}

\begin{table}[t]
\centering
\caption{Comparison of training cost and average performance between SOPD and full-trajectory OPD~(Full OPD). “min” denotes minutes.}
\label{tab:sopdvsopd}
\small
\setlength{\tabcolsep}{8pt}
\renewcommand{\arraystretch}{1.15}
\begin{tabular}{l|cccc}
\toprule
Method
& Sampling (min)
& Optimization (min)
& Total (min/iteration) & PSNR~(dB)  \\
\midrule
Full OPD~($w$=40) & 3.06 & 13.70 & 16.76 & 27.59 \\
\rowcolor{lightpink}SOPD~($w$=5) & 3.06 & 1.74 (\textbf{7.9$\times$}) & 4.80 (\textbf{3.50$\times$}) & 27.55\\
\bottomrule
\end{tabular}
\vspace{-2mm}
\end{table}

\noindent\textbf{Training efficiency.} We compare the training cost of SOPD and full-trajectory OPD on 8 A800 GPUs in Table~\ref{tab:sopdvsopd}. It can be observed that the optimization stage accounts for most of the training time. By restricting gradient computation to sampled trajectory windows, SOPD reduces the optimization time by 7.9$\times$ and the overall iteration time by 3.5$\times$, while maintaining comparable restoration performance.

\noindent\textbf{Analysis.} To further investigate the effectiveness of SOPD, we conduct a feature separability analysis of TF-UIR, TF-UIR w/ Prompt, and SOPD-UIR across seven restoration tasks. We select 100 images per task and evaluate all models using identical initial noise for each input image and 40-step sampling. At denoising steps $0,5,\dots,35$, we mean-pool image tokens from the 11 selected DiT blocks (indices $20,24,\dots,56,59$) and evaluate the pooled features using three separability metrics: silhouette score~\cite{rousseeuw1987silhouettes}, $\mathrm{FDR}_{\min}$, and DBI~\cite{davies1979cluster}.
Detailed descriptions are provided in \textbf{Appendix~\ref{sec:suppl:analysis}}. Fig.~\ref{fig:analysis} reports each block's scores averaged over the eight sampled steps. SOPD-UIR achieves higher separability than TF-UIR and achieves comparable or slightly better results than TF-UIR w/ Prompt. These results indicate that SOPD enhances feature separability across degradation types without explicit degradation prompts.

\vspace{1mm}
\noindent Additional ablations on continued TF-UIR training, SOPD with RL-based teachers, standard off-policy distillation, sub-trajectory sampling, and window size are provided in \textbf{Appendix~\ref{sec:suppl:ablation}}.
\section{Conclusion}
\label{sec:Conclusion}
We proposed SOPD-UIR, an OPD-based post-training framework for improving generative UIR without modifying the model architecture. We identified teacher capability and the choice of distillation objective as two key factors for effective OPD in generative UIR. Accordingly, we employed independently trained task-specific teachers and velocity-space alignment to guide the unified model along its own generation trajectories. To improve training efficiency, we introduced sub-trajectory OPD, which restricts gradient computation to randomly sampled local windows while preserving complete on-policy rollouts. We further showed that the performance gains can be retained after single-step distillation. Extensive experiments demonstrated that SOPD-UIR effectively improves both reconstruction fidelity and perceptual quality, achieving superior performance over existing generative UIR methods.

\noindent\textbf{Limitations}. Our framework currently relies on independently trained task-specific teachers, which incurs additional training costs. Exploring more efficient ways to obtain task-specific supervision remains an important direction for further investigation.

\clearpage
\begin{center}
  \vspace*{-0.5em}
  {\Large\bfseries Appendix to}\\[0.4em]
  {\Large\bfseries ``SOPD-UIR: Generative Unified Image Restoration via}\\[0.2em]
  {\Large\bfseries Sub-trajectory On-Policy Distillation''}
  \vspace{1em}
\end{center}
\appendix
\renewcommand{\thefigure}{S\arabic{figure}}
\renewcommand{\thetable}{S\arabic{table}}
\renewcommand{\thealgorithm}{S\arabic{algorithm}}
\renewcommand{\theHfigure}{S\arabic{figure}}
\renewcommand{\theHtable}{S\arabic{table}}
\renewcommand{\theHalgorithm}{S\arabic{algorithm}}
\setcounter{figure}{0}
\setcounter{table}{0}
\setcounter{algorithm}{0}
\noindent
The following materials are provided in this appendix:

\vspace{+1mm}
\begin{enumerate}[leftmargin=1.5em]
    \item[\textbf{\ref{sec:suppl:TF-UIR}\textcolor{polyureddark}{.}}] The framework and training details of TF-UIR and task-specific teacher (referring to Sec.~\ref{sec:method} in the main paper);
    \item[\textbf{\ref{sec:suppl:SOPD}\textcolor{polyureddark}{.}}] Sub-trajectory On-Policy Distillation (referring to Sec.~\ref{sec:subtrajectory} in the main paper);
    \item[\textbf{\ref{sec:suppl:single}\textcolor{polyureddark}{.}}] Single-step finetuning (referring to Sec.~\ref{sec:single_step} in the main paper);
    \item[\textbf{\ref{sec:suppl:dataset}\textcolor{polyureddark}{.}}] Training datasets (referring to Sec.~\ref{sec:Experiment} in the main paper);
    \item[\textbf{\ref{sec:suppl:ablation}\textcolor{polyureddark}{.}}] Ablation study (referring to Sec.~\ref{sec:Experiment} in the main paper);
    \item[\textbf{\ref{sec:suppl:analysis}\textcolor{polyureddark}{.}}] Feature separability analysis (referring to Sec.~\ref{sec:Experiment} in the main paper);
    \item[\textbf{\ref{sec:suppl:visual}\textcolor{polyureddark}{.}}] More visual comparisons (referring to Sec.~\ref{sec:Experiment} in the main paper).
\end{enumerate}
\vspace{-6mm}
\begin{figure*}[h!]
    \centering
    \includegraphics[width=\linewidth]{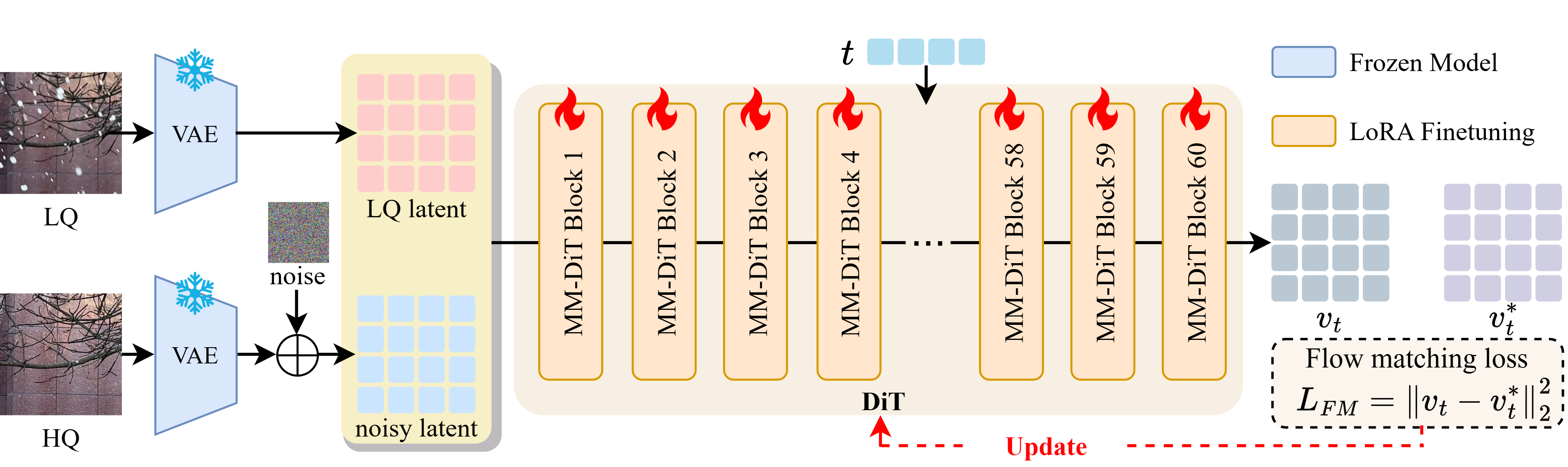}
    \caption{Training framework of TF-UIR. We insert trainable LoRA modules into each MM-DiT block and optimize them using the flow-matching objective to equip the pretrained model with unified image restoration capabilities.}
    \label{fig:TFmodel}
    \vspace{-10mm}
\end{figure*}

\section{Framework and Training Details of TF-UIR and Task-Specific Teacher}
\label{sec:suppl:TF-UIR}

\subsection{TF-UIR}
We build the Task-prompt-Free UIR (TF-UIR) baseline upon the pretrained Qwen-Image-Edit~\cite{Qwen-Image-Edit}, as shown in \cref{fig:TFmodel}. Specifically, we insert trainable LoRA modules into each MM-DiT block and keep the pretrained model weights frozen. Given paired low-quality (LQ) and high-quality (HQ) images $(y,x)$, we first encode them into latent representations $z_{{LQ}}$ and $x_0$ using the frozen VAE, respectively. We then sample Gaussian noise $\epsilon\sim\mathcal{N}(0,I)$ and construct the noisy latent through linear interpolation:
\begin{equation}
x_t=(1-r_t)x_0+r_t\epsilon,
\end{equation}
where $r_t\in[0,1]$ denotes the noise level determined by the noise scheduler. The corresponding target velocity is defined as
\begin{equation}
v_t^*=\epsilon-x_0,
\end{equation}
which is obtained from the difference between the sampled Gaussian noise and the clean HQ latent. The model takes the noisy latent $x_t$, timestep $t$, and LQ condition $z_{{LQ}}$ as inputs to predict the velocity $v_\theta(x_t,t,z_{{LQ}})$. We optimize the LoRA parameters using the standard flow-matching objective:
\begin{equation}
\mathcal{L}_{{FM}}
=
\left\|
v_\theta(x_t,t,z_{{LQ}})
-v_t^*
\right\|_2^2.
\end{equation}

By training on diverse datasets without task-specific prompts, TF-UIR learns to handle multiple image degradations within a unified model. The resulting multi-step TF-UIR model serves as the initialization for subsequent SOPD post-training.

\subsection{Training of Task-Specific Teachers}

To construct task-specific teachers, we extend TF-UIR by introducing an additional task prompt to explicitly specify the target restoration task. Specifically, for each restoration task $k$, we construct an independent teacher model $T_{\phi_k}$ based on TF-UIR and finetune it exclusively on the corresponding training dataset $\mathcal{D}_k$. Unlike TF-UIR, which performs restoration without task-specific prompts, each teacher takes an additional task prompt $c_k$ as input. All other training settings remain identical to those used for TF-UIR, including the LoRA-based finetuning strategy and the flow-matching objective.

Given an LQ-HQ image pair $(y,x)$, we first obtain their latent representations $z_{{LQ}}$ and $x_0$ using the frozen VAE. We then sample Gaussian noise $\epsilon\sim\mathcal{N}(0,I)$ and construct the noisy latent and target velocity following the same flow-matching formulation as TF-UIR:
\begin{equation}
x_t=(1-r_t)x_0+r_t\epsilon,
\qquad
v_t^*=\epsilon-x_0,
\end{equation}
where $r_t$ denotes the noise level determined by the scheduler. The task-specific teacher predicts the velocity conditioned on the noisy latent, LQ latent, and task prompt, \ie, $v_{\phi_k}(x_t,t,z_{{LQ}},c_k)$. Its training objective is formulated as:
\begin{equation}
\mathcal{L}_{{FM}}
=
\left\|
v_{\phi_k}(x_t,t,z_{{LQ}},c_k)
-v_t^*
\right\|_2^2.
\end{equation}

By independently training each teacher on its corresponding restoration dataset, we obtain a set of specialized teachers $\mathcal{T}=\{T_{\phi_k}\}_{k=1}^{M}$, where $M$ denotes the number of restoration tasks. These teachers are kept frozen during subsequent SOPD training and provide task-specific velocity supervision to the task-prompt-free student.

\begin{algorithm}[t]
\caption{Sub-trajectory On-Policy Distillation}
\label{alg:sopd}
\begin{algorithmic}[1]
\Require Student $S_\theta$ initialized from TF-UIR;
frozen teachers $\{T_{\phi_k}\}_{k=1}^{M}$;
training datasets $\{\mathcal{D}_k\}_{k=1}^{M}$; task-specific prompts $\{c_k\}_{k=1}^{M}$;
window size $w$; rollout steps $T$
\Ensure Updated student parameters $\theta$

\For{each training epoch}
    \Statex \textbf{Sampling:}
    \State Sample $s \sim
    \mathcal{U}(\{1,\ldots,T-w+1\})$
    \Comment{Uniform window sampling}
    \State Synchronize $s$ across distributed ranks

    \For{each training batch $\mathcal{B}$}
        \State Initialize accumulated gradients

        \For{each sample $(y,k,c_k)\in\mathcal{B}$}
        \Comment{$y$: LQ image from $\mathcal D_k$}
            \State $z_{{LQ}} \gets
            \mathrm{VAE}(y)$

            \State $\tau^S=\{x_j^S\}_{j=0}^{T}
            \gets \mathrm{Rollout}(S_\theta,
            z_{{LQ}},T)$
            \Comment{Full rollout without gradients}

            \State $\mathcal{W}_s^S \gets
            \{x_s^S,x_{s+1}^S,\ldots,x_{s+w-1}^S\}$
            \Comment{Extract $w$ consecutive states}
            
            \State $\bar{\mathcal{W}}_s^S \gets
            \mathrm{stopgrad}(\mathcal{W}_s^S)$
            \Comment{Detach sampled states}

            \Statex \textbf{Optimization:}
            \For{$j=s,\ldots,s+w-1$}
                \State $\hat{v}_j^{tea}
                \gets T_{\phi_k}(\bar{x}_j^S,
                z_{{LQ}},t_j,c_k)$
                \Comment{Frozen teacher with task prompt}

                \State $\hat{v}_j^{stu}
                \gets S_\theta(\bar{x}_j^S,
                z_{{LQ}},t_j)$
                \Comment{Student prediction}

                \State $\ell_j
                \gets \|\hat{v}_j^{stu}
                -\hat{v}_j^{tea}\|_2^2$

                \State Backpropagate $\ell_j$
                and accumulate student gradients
            \EndFor
        \EndFor

        \State Update student LoRA parameters
        using accumulated gradients
    \EndFor
\EndFor
\end{algorithmic}
\end{algorithm}

\section{Sub-trajectory On-Policy Distillation}
\label{sec:suppl:SOPD}

The detailed SOPD training procedure is outlined in \cref{alg:sopd}, which consists of two stages: sampling and optimization.

\vspace{+1mm}
\noindent\textbf{Sampling.} At the beginning of each training epoch, we uniformly sample a starting timestep $s$ and synchronize it across distributed ranks. For each training sample, the student first generates a complete $T$-step denoising trajectory without gradient tracking. We then extract $w$ consecutive states starting from $s$ and detach them from the computational graph, forming the sampled sub-trajectory for subsequent distillation.

\vspace{+1mm}
\noindent\textbf{Optimization.} For each sampled state, the student and the corresponding frozen task-specific teacher independently predict their velocities. The teacher takes the LQ condition, sampled state, and corresponding task-specific prompt as inputs, whereas the student takes only the LQ condition and sampled state. We compute the velocity-matching loss between their predictions and back-propagate it only through the student. Gradients are accumulated across the sampled $w$ steps and training batch before updating the student LoRA parameters. 

\section{Single-step Finetuning}
\label{sec:suppl:single}

\noindent\textbf{Self-consistency Loss.}
Following Shortcut Models~\cite{frans2025one}, we enforce consistency between a single denoising step of size $d$ and two consecutive steps of size $d/2$. Given a noisy latent $x_t$, the intermediate state is obtained as:
\begin{equation}
x'_{t-d/2}
=
x_t-\frac{d}{2}
v_\theta(x_t,t,d/2,z_{LQ}).
\end{equation}
The self-consistency target is then constructed by averaging the velocity predictions of the two half-steps:
\begin{equation}
\begin{aligned}
v_{\mathrm{SC}} = \operatorname{sg}\Big(
\frac{1}{2}\big[v_\theta(x_t,t,d/2,z_{LQ})
+{}v_\theta(x'_{t-d/2},t-d/2,d/2,z_{LQ})
\big]\Big).
\end{aligned}
\end{equation}
Accordingly, the self-consistency loss is formulated as:
\begin{equation}
\mathcal{L}_{\mathrm{SC}}
=
\left\|
v_\theta(x_t,t,d,z_{LQ})
-v_{\mathrm{SC}}
\right\|_2^2.
\end{equation}
Here, $d$ is the denoising step size, and $\operatorname{sg}(\cdot)$ denotes the stop-gradient operation.

\vspace{+1mm}
\noindent\textbf{Training Details.}
We initialize the single-step model from the pretrained multi-step SOPD-UIR and introduce an additional step-size embedding branch to encode \(d\) through sinusoidal positional encoding and a zero-initialized MLP. Following Shortcut Models, we jointly optimize the single-step model through two branches: velocity supervision and self-consistency. The velocity-supervision branch uses the frozen multi-step SOPD-UIR to provide restoration-oriented velocity targets for the single-step model. Specifically, the single-step model is conditioned on $d=0$, and its velocity predictions are aligned with those of the frozen multi-step model. This encourages the single-step model to retain the restoration capabilities. Meanwhile, the self-consistency branch enforces consistency between a single step of size $d$ and two consecutive half-steps, progressing from $t$ to $t-d/2$ and then to $t-d$. This enables the model to learn consistent predictions across different step sizes and approximate the multi-step denoising process with a single step of size $d=1$, enabling one-step image restoration. During inference, we set $t=1$ and $d=1$ to restore the degraded image in a single denoising step.

\section{Training Datasets}
\label{sec:suppl:dataset}

\begin{table*}[t]
\centering
\small
\caption{Training datasets and task-specific prompts for seven image restoration tasks.}
\label{tab:training_datasets_prompts}
\begin{tabular}{
>{\raggedright\arraybackslash}m{0.16\textwidth}
>{\raggedright\arraybackslash}m{0.35\textwidth}
>{\raggedright\arraybackslash}m{\dimexpr0.49\textwidth-6\tabcolsep\relax}
}
\toprule
\textbf{Task} & \textbf{Training datasets} & \textbf{Task-specific prompt} \\
\midrule
\rowcolor{gray!10}
Image deblurring
& GoPro~\cite{gopro}, RealBlur~\cite{rim2020realblur}
& Restore this image to a clean and clear state. The image is degraded by blurring. \\
\rowcolor{white}
Image desnowing
& Snow100K~\cite{liu2018desnownet}, WeatherBench (snow subset)~\cite{guan2025weatherbench}
& Remove the snow. Restore this image degraded by snow to a clean and clear state \\
\rowcolor{gray!10}
Low-light image enhancement
& UHD-LL~\cite{uhdll}, LSRW~\cite{hai2023r2rnet}
& Restore this image degraded by low light to normal lighting, and make it clean and clear. \\
\rowcolor{white}
Image denoising
& DIV2K~\cite{div2k} (synthetic Gaussian noise), SIDD~\cite{sidd} (real-world noise)
& Restore this image to a clean and clear state. The image is degraded by noise. \\
\rowcolor{gray!10}
Image deraining
& Rain13K~\cite{msfnet}, FoundIR~\cite{li2025foundir}, RainDS-real~\cite{rainds}, RainDrop~\cite{jin2024raindropclarity}, RealRain-1K~\cite{RealRain-1K}, UAV-Rain1k~\cite{uav-rain1k}
& Remove the rain. Restore this image degraded by rain to a clean and clear state. \\
\rowcolor{white}
Image dehazing
& WeatherBench (haze subset)~\cite{guan2025weatherbench}
& Remove the haze. Restore this image degraded by haze to a clean and clear state. \\
\rowcolor{gray!10}
Image super-resolution
& LSDIR~\cite{li2023lsdir} (30,000 randomly cropped HR patches of $512\times512$ pixels); paired LR/HR data generated using the Real-ESRGAN degradation pipeline~\cite{wang2021realesrgan}
& Restore this image to a clean and clear state. The image may be degraded by noise, blurring, compression artifacts, or combinations of these. \\
\bottomrule
\end{tabular}
\end{table*}

Table~\ref{tab:training_datasets_prompts} summarizes the training datasets and task-specific prompts for seven image restoration tasks. The training data cover both real-world and synthetic degradations. Task-specific prompts, which are used only for the teacher models, describe the degradation characteristics and desired restoration outcomes.

\section{Ablation Study}
\label{sec:suppl:ablation}

\subsection{Ablation Study on Basic Settings}

Table~\ref{tab:ablation_basic} compares SOPD-UIR with the TF-UIR baseline,  TF-UIR with continued training~(TF-UIR w/ CT), TF-UIR with standard off-policy distillation (TF-UIR w/ off-policy), and SOPD with RL-based teachers (SOPD-UIR w/ RL teacher). TF-UIR w/ CT denotes the baseline further trained for 3,000 iterations. TF-UIR w/ off-policy is obtained by distilling TF-UIR using the standard off-policy distillation procedure. Specifically, TF-UIR w/ off-policy retains the velocity-matching objective of SOPD-UIR but replaces the distillation inputs obtained from the student's own rollouts with noisy latents constructed from HQ latents. SOPD-UIR w/ RL teacher denotes a variant of SOPD-UIR in which the task-specific teachers are replaced with the RL-trained teachers. Both TF-UIR w/ CT and TF-UIR w/ off-policy improve upon TF-UIR, indicating the benefits of additional training and teacher supervision. However, SOPD-UIR achieves further improvements across all full-reference metrics, reaching 27.5544 dB PSNR and 0.8162 SSIM, while obtaining lower LPIPS, FID, and DISTS. It also yields smaller deviations from GT NR-IQA scores on MUSIQ and AFINE-NR. Notably, compared with TF-UIR w/ off-policy, SOPD-UIR improves PSNR by 0.4383 dB and reduces FID from 36.3510 to 35.6037. These results demonstrate the effectiveness of SOPD in transferring task-specific restoration capabilities to a unified student. Moreover, SOPD-UIR achieves a clear performance advantage over SOPD-UIR w/ RL teacher, suggesting that RL-based teacher construction does not necessarily provide more effective supervision for image restoration.

\begin{table*}[t]
\centering
\small
\caption{Average performance comparison of SOPD-UIR with the baseline~(TF-UIR), TF-UIR with continued training~(TF-UIR w/ CT), SOPD with RL-based teachers~(SOPD-UIR w/ RL teacher), and standard off-policy distillation~(TF-UIR w/ off-policy) across seven image restoration tasks. The~$\Delta$ columns report absolute deviations from GT NR-IQA scores~(provided in the GT row). The best and second-best results are highlighted in \sopdbest{Red} and \sopdsecond{Blue}, respectively.}
\label{tab:ablation_basic}
\resizebox{\textwidth}{!}{%
\begin{tabular}{l*{9}{c}}
\toprule
\textbf{Method}
& PSNR$\uparrow$ & SSIM$\uparrow$ & LPIPS$\downarrow$
& FID$\downarrow$ & DISTS$\downarrow$
& AFINE-FR$\downarrow$
& $\Delta$MUSIQ$\downarrow$
& $\Delta$MANIQA$\downarrow$
& $\Delta$AFINE-NR$\downarrow$\\
\midrule
TF-UIR
& 26.5171 & 0.7994 & 0.1806 & 38.6915 & 0.1124
& -1.5527 & 2.6905 & \sopdbest{0.0177} & 0.0515 \\
TF-UIR w/ CT & 26.7956 & 0.8040 & 0.1757 & 37.8088 & 0.1103 & -1.5675 & 2.4964 & 0.0225 & 0.0408 \\
TF-UIR w/ off-policy & \sopdsecond{27.1161} & \sopdsecond{0.8117} & \sopdsecond{0.1717} & \sopdsecond{36.3510} & \sopdsecond{0.1070} & \sopdsecond{-1.6001} & \sopdsecond{2.4565} & 0.0262 & \sopdsecond{0.0374} \\
SOPD-UIR w/ RL teacher & 26.7583 & 0.8068 & 0.1769 & 38.7135 & 0.1095 & -1.5594 & 2.5397 & 0.0239 & 0.0393 \\
\rowcolor{lightpink}SOPD-UIR
& \sopdbest{27.5544} & \sopdbest{0.8162} & \sopdbest{0.1647} & \sopdbest{35.6037} & \sopdbest{0.1035}
& \sopdbest{-1.6231} & \sopdbest{1.7923} & \sopdsecond{0.0212} & \sopdbest{0.0360} \\
\midrule
GT
& -- & -- & -- & -- & --
& -- & 54.8307 & 0.5755 & -0.8494 \\
\bottomrule
\end{tabular}%
}
\end{table*}

\subsection{Ablation Study on Sub-trajectory Sampling}

As shown in Table~\ref{tab:window_sampling}, we compare SOPD with three fixed-window sampling strategies: SOPD-First5, SOPD-Middle5, and SOPD-Last5, which perform distillation using only the first, middle, and last five denoising states, respectively. Among the fixed-window strategies, SOPD-First5 achieves the best overall performance, followed by SOPD-Middle5 and SOPD-Last5, suggesting that supervision at earlier, noisier denoising stages may be more beneficial for image restoration. Nevertheless, SOPD with random window sampling achieves the best results across all metrics, highlighting the importance of supervision across different denoising stages.

\begin{table}[htbp]
\centering
\caption{Average performance comparison of different sub-trajectory sampling strategies across seven image restoration tasks. SOPD-First5, SOPD-Middle5, and SOPD-Last5 denote SOPD training using only the first, middle, and last five denoising states, respectively, while SOPD (Ours) adopts random window sampling.}
\label{tab:window_sampling}
\small
\setlength{\tabcolsep}{8pt}
\renewcommand{\arraystretch}{1.15}
\begin{tabular}{l|ccccc}
\toprule
Method
& PSNR~(dB)
& LPIPS
& FID & DISTS & $\Delta$MANIQA$\downarrow$  \\
\midrule
SOPD-First5 & 27.4307 & 0.1663 & 36.5347 & 0.1067 & 0.0234 \\
SOPD-Middle5 & 27.3705 & 0.1681 & 36.9937 & 0.1066 & 0.0293
 \\
SOPD-Last5 & 26.8349 & 0.175 & 37.4182 & 0.1103 & 0.0291
 \\
 \rowcolor{lightpink}SOPD~(Ours) & 27.5544 & 0.1647 & 35.6037 & 0.1035 & 0.0212 \\
\bottomrule
\end{tabular}
\end{table}
\begin{table}[htbp]
\centering
\caption{Average performance comparison of different sub-trajectory window sizes ($w$) in SOPD across seven image restoration tasks. $w=40$ corresponds to full-trajectory OPD, while $w=5$ and $w=1$ use sampled sub-trajectories of different lengths.}
\label{tab:window_size}
\small
\setlength{\tabcolsep}{8pt}
\renewcommand{\arraystretch}{1.15}
\begin{tabular}{l|ccccc}
\toprule
Method
& PSNR~(dB)
& LPIPS
& FID & DISTS & $\Delta$MANIQA$\downarrow$  \\
\midrule
SOPD~($w$=40) & 27.5926 & 0.1645 & 35.4989 & 0.1023 & 0.0199 \\
\rowcolor{lightpink}SOPD~($w$=5) & 27.5544 & 0.1647 & 35.6037 & 0.1035 & 0.0212 \\
SOPD~($w$=1) & 27.4014 & 0.1677 & 35.7981 & 0.1052 & 0.0229 \\
\bottomrule
\end{tabular}
\end{table}

\subsection{Ablation Study on Sub-trajectory Window Size}

We conduct an ablation study on the sub-trajectory window size $w$, as shown in Table~\ref{tab:window_size}. The results suggest that optimizing the full trajectory at each iteration is not essential for effective distillation, as even SOPD ($w$=1) yields only a modest performance drop compared with full-trajectory OPD ($w$=40). Although SOPD ($w$=40) achieves the best results across all metrics, its PSNR advantage over SOPD ($w$=5) is only 0.0382 dB. We therefore adopt SOPD ($w$=5) as the default setting, maintaining comparable restoration performance while restricting gradient computation to five denoising steps per iteration.

\section{Feature Separability Analysis}
\label{sec:suppl:analysis}

We collect 700 degraded images (100 per task) across seven restoration tasks. All models use identical initial noise and a deterministic 40-step sampling process. At denoising steps $\{0,5,\ldots,35\}$, we extract features from 11 DiT blocks (indices $20,24,\ldots,56,59$), retain only image tokens, and mean-pool them into one feature vector per image. The features are then channel-wise standardized and reduced to 50 dimensions using PCA.

To quantify the separability of the extracted features across degradation types, we employ three complementary metrics: the Silhouette Score, which measures intra-class compactness and inter-class separation; $\mathrm{FDR}_{\min}$, which evaluates the separability of the least distinguishable pair of degradation classes; and the Davies--Bouldin Index (DBI), which assesses cluster compactness relative to inter-class separation. The Silhouette Score~\cite{rousseeuw1987silhouettes} is defined as:
\begin{equation}
S_{\mathrm{sil}}=\frac{1}{N}\sum_{i=1}^{N}
\frac{b(i)-a(i)}{\max\{a(i),b(i)\}},
\end{equation}
where $a(i)$ and $b(i)$ denote the average intra-class distance and the minimum average distance to other classes, respectively. The Minimum Fisher Discriminant Ratio ($\mathrm{FDR}_{\min}$) is defined as
\begin{equation}
\mathrm{FDR}_{\min}=
\min_{i\neq j}
\frac{\|\boldsymbol{\mu}_i-\boldsymbol{\mu}_j\|_2^2}
{\operatorname{tr}(\boldsymbol{\Sigma}_i)+
\operatorname{tr}(\boldsymbol{\Sigma}_j)},
\end{equation}
where $\boldsymbol{\mu}_i$ and $\boldsymbol{\Sigma}_i$ denote the feature mean and covariance of class $i$, respectively, and \(\operatorname{tr}(\cdot)\) denotes the matrix trace. The Davies--Bouldin Index (DBI)~\cite{davies1979cluster} is calculated as:
\begin{equation}
\mathrm{DBI}=\frac{1}{K}\sum_{i=1}^{K}
\max_{j\neq i}\frac{S_i+S_j}{M_{ij}},
\end{equation}
where $S_i$ denotes the average distance to the centroid of class $i$, and $M_{ij}$ denotes the distance between the centroids of classes $i$ and $j$. A lower DBI indicates more compact clusters and better inter-class separation.

\begin{figure}[h!]
    \centering
    \includegraphics[width=0.9\linewidth]{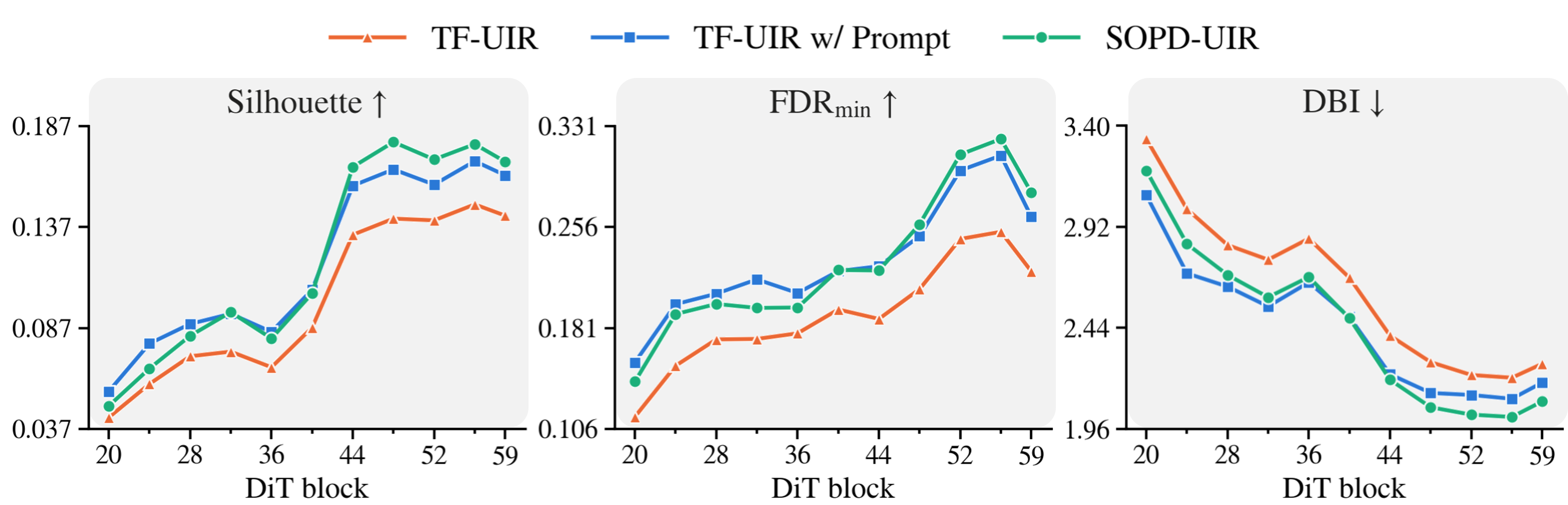}
    \vspace{-2mm}
    \caption{Separability analysis of DiT features from TF-UIR, TF-UIR w/ Prompt, and SOPD-UIR.}
    \label{fig:suppl_analysis}
\end{figure}

Higher Silhouette Scores and $\mathrm{FDR}_{\min}$ values, together with lower DBI values, indicate better feature separability. The comparisons across the selected DiT blocks are presented in Fig.~\ref{fig:suppl_analysis}. Overall, SOPD-UIR exhibits better feature separability than TF-UIR across the three metrics, particularly in deeper blocks. Compared with TF-UIR w/ Prompt, SOPD-UIR achieves comparable or slightly better separability. These results suggest that SOPD improves the discriminability of degradation-related features without relying on explicit task prompts.

\section{More Visual Comparisons}
\label{sec:suppl:visual}

\begin{figure}[p]
    \centering
    \includegraphics[width=0.95\linewidth]{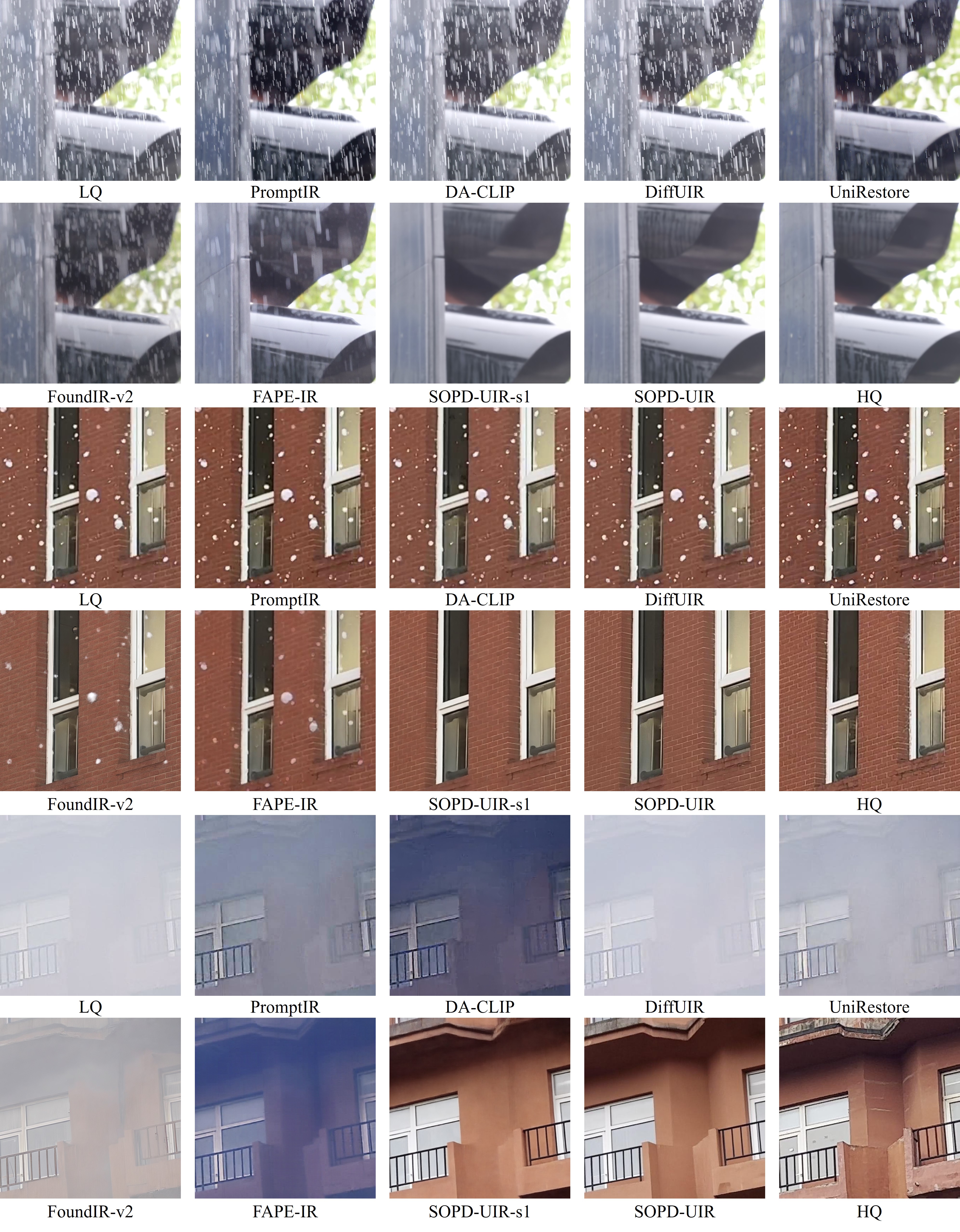}
    \vspace{-2mm}
    \caption{Visual comparisons with state-of-the-art UIR methods on deraining (top), desnowing (middle), and dehazing (bottom). Our SOPD-UIR and its one-step variant achieve more effective degradation removal.}
    \label{fig:visual1}
\end{figure}

\begin{figure}[p]
    \centering
    \includegraphics[width=0.95\linewidth]{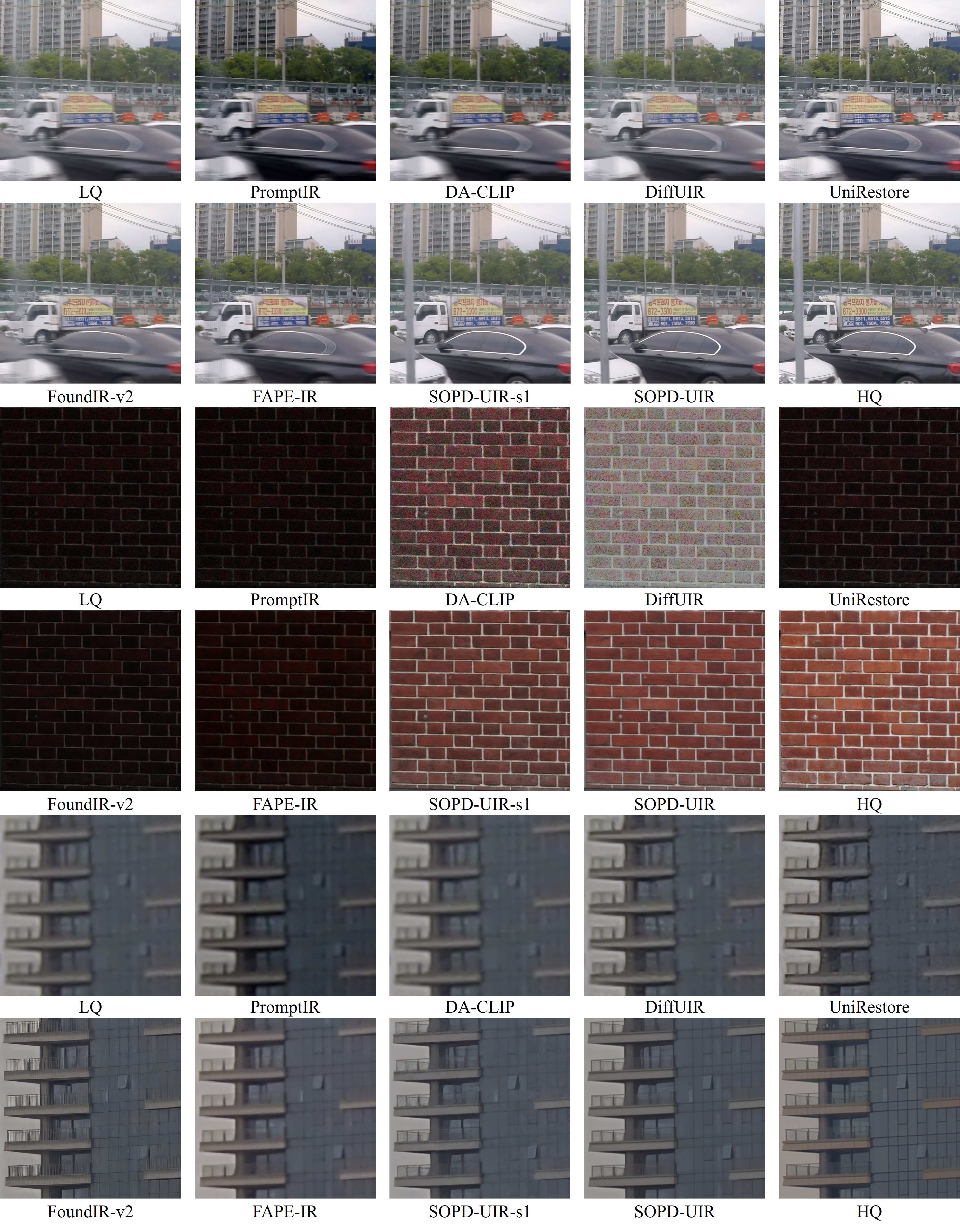}
    \vspace{-2mm}
    \caption{Visual comparisons with state-of-the-art UIR methods on deblurring (top), low-light enhancement and denoising (middle), and super-resolution (bottom). Both SOPD-UIR and its one-step variant recover finer details and sharper structures with fewer artifacts.}
    \label{fig:visual2}
\end{figure}

We provide additional visual comparisons of SOPD-UIR and its one-step variant, SOPD-UIR-s1, with state-of-the-art UIR methods, including PromptIR~\cite{PromptIR}, DA-CLIP~\cite{DA-CLIP}, DiffUIR~\cite{diffuir}, UniRestore~\cite{unirestore}, FoundIR-v2~\cite{foundirv2}, and FAPE-IR~\cite{fapeir}. \cref{fig:visual1,fig:visual2} compare different methods in terms of degradation removal, detail recovery, and structural preservation. In Fig.~\ref{fig:visual1}, the competing methods leave residual rain streaks or snow particles, whereas SOPD-UIR and SOPD-UIR-s1 remove these degradations more effectively while preserving the underlying structures. In the desnowing example, both models recover clearer brick patterns and more distinct window boundaries. In Fig.~\ref{fig:visual2}, our methods recover sharper vehicle contours, clearer brick patterns, and more distinct building structures. SOPD-UIR-s1 retains visual quality comparable to that of the multi-step model with single-step inference.

\clearpage
{
  \small
  \bibliographystyle{ieeenat_fullname}
  \bibliography{main}
}

\end{document}